\documentclass[letterpaper]{article}
\PassOptionsToPackage{dvipsnames}{xcolor}
\usepackage{aaai2027}
\usepackage[hyphens]{url} 
\usepackage{graphicx}
\usepackage{subcaption}
\usepackage{natbib} 
\usepackage{caption}
\usepackage{algorithm}

\usepackage{algpseudocode}
\usepackage{bm}

\usepackage{newfloat}
\usepackage{listings}
\usepackage{amsmath}
\usepackage{amssymb}

\DeclareCaptionStyle{ruled}{labelfont=normalfont,labelsep=colon,strut=off}
\floatstyle{ruled}
\newfloat{listing}{tb}{lst}{}
\floatname{listing}{Listing}

\usepackage{comment}
\usepackage{array}

\usepackage{amsthm} 
\usepackage{multirow}

\newtheorem{definition}{Definition}
\newtheorem{lemma}{Lemma}
\newtheorem{theorem}{Theorem}

\theoremstyle{remark}

\usepackage{tabularx}

\newcolumntype{Y}{>{\centering\arraybackslash}X}

\newcommand{\tablehead}[1]{\textbf{#1}}
\newcommand{\paramcount}[1]{
  \textcolor{Blue}{\textbf{[#1]}}
}

\newcommand{\transp}[5]{T_{#1}^{#2}(#3\to#4 \mid #5)}

\newcommand{\fullpi}[2]{\pi_{#1}(#2)}            
\newcommand{\fullprop}[3]{q_{#1}(#2 \mid #3)}    
\newcommand{\resid}[3]{r_{#1}(#2 \mid #3)}       

\newcommand{\Pk}[1]{\mathcal{P}_{#1}}
\newcommand{\Pkc}[1]{\overline{\mathcal{P}_{#1}}}
\newcommand{\Bk}[1]{\mathcal{B}_{#1}}
\newcommand{\comp}[1]{\overline{\btheta}_{\Pk{#1}}}       

\newcommand{\phik}[1]{\phi_{#1}}

\newcommand{\TV}{\mathrm{TV}}

\newcommand{\xizero}[1]{\xi_0^{(#1)}}

\newcommand{\btheta}{{\theta}}
\newcommand{\Tkn}[3]{T_#1^{(#2),#3}}
\newcommand{\Tk}[2]{T_{#1}^{(#2)}}
\newcommand{\Tcycle}{T^{\mathrm{cycle}}}
\newcommand{\xijk}[1]{\xi_j^{(#1)}}
\newcommand{\xicycle}{\xi^{\mathrm{cycle}}}
\newcommand{\rhok}[1]{\rho_j^{(#1)}}

\newcommand{\Mj}{M_j}

\newcommand\name{SPIFFY-MCMC}
\newcommand{\Accept}[2]{\mathcal{A}_j(#1 \!\to\! #2)}

\newcommand{\thetaidx}[3]{{\theta}_{\mathcal{P}_{#1}}^{#2,#3}}       
\newcommand{\thetaidxt}[3]{\tilde{{\theta}}_{\mathcal{P}_{#1}}^{#2,#3}} 
\newcommand{\thetaidxc}[1]{{\theta}_{\,\overline{\mathcal{P}}_{#1}}}

\newcommand{\thetasim}[1]{{\theta}_{\mathcal{P}_{#1}}}                
       
\newcommand{\thetasimc}[1]{{\theta}_{\,\overline{\mathcal{P}}_{#1}}}

\usepackage{booktabs}
\usepackage{bm}
\usepackage{enumitem}
\usepackage{cleveref}   

\title{
SPIFFY-MCMC: Speed-Partitioned InFerence with Fidelity laYers for MCMC\\
}
\author {
    Haoyu Sang\textsuperscript{\rm 1},
    Harini Venkatesan\textsuperscript{\rm 2},
    Christian R. Shelton\textsuperscript{\rm 2},
    Simeon Bird\textsuperscript{\rm 1},
    Helena Garcia Escudero \textsuperscript{\rm 3},
}
\affiliations {
    \textsuperscript{\rm 1}Department of Physics and Astronomy, University of California, Riverside, CA 92521, USA\\
    \textsuperscript{\rm 2}Department of Computer Science and Engineering, University of California, Riverside, CA 92521, USA\\
    \textsuperscript{\rm 3}Department of Physics and Astronomy, University of Southern California, Los Angeles, CA 90007, USA\\
    hsang012@ucr.edu, hvenk001@ucr.edu, cshelton@cs.ucr.edu, sbird@ucr.edu, hgarciae@usc.edu
}

\begin{document}

\maketitle

\begin{abstract}
Markov chain Monte Carlo (MCMC) methods are widely used to draw samples from complex probability distributions when direct analytical solutions are infeasible. 
Multi-fidelity MCMC methods accelerate inference by exploiting cheap, low fidelity approximations to more quickly explore the sample space.
Fast-slow methods accelerate inference by partitioning variables into ``slow'' and ``fast'' sets, exploiting the fact that updates to the ``fast'' parameters
are computationally faster.
Treating both fidelity levels and fast-slow parameters as exploitable resources, we introduce \name, which gets the best of both worlds: It inherits the mixing gains of multi-fidelity approximation while also exploiting the low marginal cost of forward-model-free nuisance parameters. Experimental results show that \name\ outperforms both of these approaches across Gaussian process regression and two different scientific domains: cosmology and seismology. We also prove rigorous theoretical guarantees including convergence rates and a cost-optimal oversampling schedule that motivates the power-law used in practice.
\end{abstract}

\section{Introduction}

MCMC methods are widely used for Bayesian inference in scientific applications, where the goal is often to estimate the posterior distribution of model parameters from observational data.
Given a prior distribution and a likelihood function, MCMC generates samples whose distribution approximates the target posterior after convergence, making it especially useful when the posterior cannot be evaluated analytically or integrated directly. In many applications, however, 
the likelihood evaluation requires an expensive forward model or numerical simulation, so standard Metropolis-Hastings MCMC \citep{Metropolis1953, Hastings1970} can be computationally costly, particularly when the chain mixes slowly and many correlated samples are needed for accurate posterior estimates. 

Two distinct sources of structure are common in these problems, and each can be exploited to reduce cost. First, many models allow a hierarchy of fidelities. Cheaper, coarser approximations of the forward model can be used to construct efficient proposals, reserving expensive high-fidelity evaluations for the final acceptance step. Second, many models exhibit fast-slow structure among their parameters. Some parameters are far more expensive to update requiring an expensive evaluation, while fast parameters only require a cheap likelihood update. For instance, a global cosmological parameter requires re-running the full forward model, while a calibration offset only requires a simple rescaling of the likelihood. 
Existing approaches exploit one of these two structures at a time: multi-fidelity schedule applied uniformly across all parameters \cite{FLAREMCMC}, or a cost-based partition without an fidelity hierarchy \cite{Neal:2005}. 

In this paper, we propose \name, a MCMC framework that combines both structures. 
\name\ oversamples parameter blocks so that cheaper parameters are proposed more frequently.  Within a block, a coarse-to-fine recursive structure guides the proposals. 
Considering both structures jointly is highly efficient in practice since the two rarely occur separately. Scientific inference problems that justify a multi-fidelity approach are frequently the same problems where only a subset of parameters actually drives the expense. A method that applies a uniform fidelity schedule across all parameters in this setting spends its recursive proposal budget uniformly, even though most of the benefit comes from a few slow-mixing parameters; a method that partitions by cost but ignores fidelity approximations forgoes the reduction in expensive evaluations that coarser models offer for those slow parameters. 

We support this claim by validating \name\ against baselines for both of these structures separately on three scientific inference problems including Gaussian process regression, cosmological parameter estimation from the cosmic microwave background (CMB) data, and seismological source estimation for the 2009 L'Aquila earthquake. We derive a convergence rate for both the layer-wise recursion and block-wise mixing rate, and use this to derive cost-optimal oversampling rates.

\section{Related Work}

Several methods improve on standard Metropolis-Hastings efficiency, including gradient-based approaches \citep{Duane1987, HoffmanGelman2014} that use local derivative information. 
Chain-coupling methods \cite{MCSimulation, Marinari1992, Altekar_Dwarkadas_Huelsenbeck_Ronquist_2004, 10.1093/biomet/82.4.711, Al-Awadhi} jump between multiple chains but target a different problem than exploiting cheap approximate simulations. The Multilevel Monte Carlo framework \cite{MLMC, Giles-MLMC, hoang2013complexity, beskos2017multilevel, jasra2017multilevel, jasra2018bayesian} uses samples from every level in a telescoping estimator targeting MSE, while delayed-acceptance and multilevel methods \cite{DAMCMC, Fox1997SamplingCI, doi:10.1137/050628568, MLMCMC, doi:10.1137/22M1476770} test proposals across fidelities using a single cheap check and an adaptive error model. Related delayed-rejection and local-approximation methods \cite{Tierney1999SomeAM, reversiblejumpreject, 978393, Conrad_2016} use approximations as proposals without layered or recursive chains, and multi-fidelity Monte Carlo \cite{CaiAdams2022} forgoes convergence to the true posterior for a sign-correction estimator. Most closely related, FLARE MCMC \cite{FLAREMCMC} constructs recursive proposals from a hierarchy of fidelities but applies it uniformly across the full parameter vector. None of these methods allocate fidelity depth to cost-based parameter blocks.

A separate line of work exploits heterogeneity within the parameter vector rather than across model fidelities. Gibbs sampling \cite{4767596, Gelfand01061990, casella1992} and Metropolis-within-Gibbs \cite{muller1991generic, Gilks1995, RobertsRosenthal2004} update parameters in blocks, substituting a Metropolis step where a full conditional isn't directly sampleable. Cosmological samplers extend this with oversampling of fast nuisance blocks \cite{Lewis:2002ah, Lewis2013, TorradoLewis2019ASCL} and Neal's dragging \cite{Neal:2005}, which controls the resulting bias by interpolating fast parameters between slow-block states. 
A seperate line selects the block partition itself automatically \cite{Turek2017}. These methods partition effort by parameter cost alone: every block is still evaluated at a single fidelity, so savings from cheaper approximate models go unrealized. \name\ is, to our knowledge, the first to treat block partitioning and fidelity scheduling as a single joint problem rather than two independent techniques.

\section{Background}

\subsection{Metropolis-Hastings MCMC}
\label{mh_mcmc}

Metropolis-Hastings MCMC \citep{Metropolis1953,Hastings1970} is a general method for sampling from a target distribution $\pi({\theta})$ known up to a normalization constant. 
Given the current state ${\theta}^{(t)}$, a candidate point ${\theta}'$ is drawn from a proposal distribution
$q({\theta}'\mid{\theta}^{(t)})$. The candidate is then
accepted with probability
\begin{equation}
    \mathcal{A}
    =
    \min\left[
    1,\,
    \frac{
        \pi({\theta}')
    }{
        \pi({\theta}^{(t)})
    }
    \cdot
    \frac{
        q({\theta}^{(t)}\mid{\theta}')
    }{
        q({\theta}'\mid{\theta}^{(t)})
    }
    \right].
    \label{mh_accept}
\end{equation}
If the proposal is accepted, we set ${\theta}^{(t+1)}={\theta}'$; otherwise, the chain remains at the current point, ${\theta}^{(t+1)}={\theta}^{(t)}$.

\subsection{FLARE MCMC}

FLARE MCMC \citep{FLAREMCMC} is a multi-level MCMC framework that accelerates sampling when the likelihood can be evaluated at multiple fidelities $j \in \{0, 1, \cdots, J\}$. Consider a hierarchy of posteriors $\pi_0,\pi_1,\cdots, \pi_J$ ordered from finest ($\pi_0$, the true target) to coarsest ($\pi_J$) fidelity. At each layer $j$ and step $i$, rather than drawing a proposed move $\tilde{\theta}^i_j$ from a fixed proposal distribution, FLARE generates it by running a short Markov chain of $M$ steps at the next-coarser layer $j+1$, starting at the current state $\theta^i_j$. The final state of this inner chain is then used as the candidate. This recursion continues down to the coarsest layer, which uses a standard proposal distribution. When $j<J$, the resulting acceptance ratio is
\begin{equation}
\mathcal{A}
= \min\left[1,\frac{\pi_j(\tilde{{\theta}}_j^i)}{\pi_j({\theta}_j^i)} \cdot \frac{\pi_{j+1}({\theta}_{j+1}^i)}{\pi_{j+1}(\tilde{{\theta}}_{j+1}^i)}
\right].
\label{flare-layer-tuning-acceptance}
\end{equation}
At the coarsest fidelity $J$, it reverts to Equation \ref{mh_accept}.

To address mismatch between coarse and fine fidelity posteriors, the authors introduce a layer-tuning mechanism that smooths each coarser layer's target distribution by adding a parameter $\omega_j$ to its unnormalized density: 
$\psi_j(\theta) \propto p(\theta)\bigl(\mathcal{L}_j(\theta) + \omega_j\bigr)$, $0 < j \leq J$, where $p$ is the prior and $\mathcal{L}_j$ the layer-$j$ likelihood; $\psi_j$ is integrable under the proper priors used in all experiments.
For the rest of the paper we use $\pi(\cdot)$ to denote this tuned fidelity to keep the notation conventional. These smoothing parameters are adapted online, via gradient descent, using an update that requires no extra likelihood evaluations beyond those already computed during sampling:
\begin{equation}
    \label{grad-layer-tuning}
    \Delta \omega_{j+1} \approx 
    \frac{1}{\tilde{\pi}_{j+1}(\theta^0_{j+1}) + \omega_{j+1}} - \frac{1}{\tilde{\pi}_{j+1}(\theta^M_{j+1}) + \omega_{j+1}}
\end{equation}
is the gradient descent update for $\omega_{j+1}$ obtained by minimizing the KL divergence between two adjacent layers.

\subsection{Dragging MCMC}
\label{dragging_mcmc}

In Dragging MCMC \cite{Neal:2005}, the goal is to make large proposals in the slow variable while avoiding rejection caused by fast variables that may get rejected. Suppose the parameter $\theta = (x,y)$ decomposes into slow parameters $x$ and fast parameters $y$, and the target density $\pi(\theta) = \pi(x,y)$
can be recomputed far more cheaply after perturbing only $y$ than after perturbing $x$. A naive Metropolis-Hastings update that jointly proposes $\theta' = (x',y')$ pays the full slow-recomputation cost for a single accept/reject decision, and tends to be rejected whenever $y'$ is a poor match to the proposed slow state $x'$.

To move from $x$ to $x'$, intermediate bridge transitions are defined as $\rho_i(y; x, x') \propto \pi(x,y)^{1-\beta_i} \pi(x',y)^{\beta_i}$, where $\beta_i = \frac{i}{n-1}, i=0,1,\dots,n-1$ for some integer $n>1$, so that $\rho_0$ recovers the conditional at the current slow state. Starting from $y_0=y$, the fast variable is dragged through the sequence by running a transition invariant under each $\rho_i$, producing $y_0 \to y_1 \to \cdots \to y_{n-1}$. The resulting joint move $(x,y_0)\to(x',y_{n-1})$ is accepted with probability
\begin{equation}
    \mathcal{A} = \min \left[1, \frac{S(x\mid x')}{S(x'\mid x)} \prod_{i=0}^{n-1} \left(\frac{\pi(x',y_i)}{\pi(x,y_i)}\right)^{1/n}
    \right],
    \label{eq:neal_accept}
\end{equation}
where $S(x'\mid x)$ is the proposal density for the slow variable.

\section{\name}

In many scientific applications, different subsets of parameters have different
computational costs; some require expensive likelihood calculations, while nuisance parameters may only need a fast likelihood re-evalutaion. We introduce \name, which combines fast-slow blocking with recursive multi-fidelity structure, replacing its full-dimensional proposal with speed-adapted, fidelity-aware block updates.

\subsubsection{Blockwise proposal}
Let ${\theta}\in\mathbb{R}^{d}$ denote the full vector of sampled parameters, where each parameter takes values in the real numbers and $d$ is the total number of sampled parameters. 
We partition the parameters into $n$ disjoint blocks ordered from slow to fast, 
\begin{equation}
    \{1,\ldots,d\}
    = \Bk{1}\cup\Bk{2}\dots\cup\Bk{n}, 
    \quad
    \Bk{i}\cap\Bk{j}=\emptyset,
\end{equation}
where $i\neq j$ and parameters in the same block have the same computational footprint, i.e. varying them triggers the same set of likelihood recalculations.

Block $b$ updates its current set and freezes the slower blocks. For a
selected block $b$, the set of parameters in the proposal that may move, and its
frozen complement, are
\begin{equation}
    \Pk{b} = \Bk{b} \cup \cdots \cup \Bk{n},
    \qquad
    \Pkc{b} = \Bk{1} \cup \cdots \cup \Bk{b-1}.
    \label{construct_current_proposal_block_b}
\end{equation}
The proposal sets are nested as $\Pk{1} \supset \Pk{2} \supset \cdots \supset \Pk{n}$. Therefore, block $1$ moves everything ($\Pk{1} = \{1,\ldots,d\}$, $\Pkc{1} = \emptyset$),
and block $n$ moves only $\Bk{n}$. We write $\thetasim{b}$ for the block's
movable parameters and $\thetasimc{b}$  for the frozen ones. 

\subsubsection{Oversampling factor}

Let $d_b=|\Bk{b}|$ be the dimension of block $b$, and let $\tau_c$ be the average runtime per evaluation of component $c$.
We define a footprint matrix $A_{bc} = 1$ if varying a parameter in block $\Bk{b}$ requires recomputing component $c$, otherwise $A_{bc} = 0$.
Its cumulative cost for the block $b$ is
\begin{equation}
    C_b
    =
    \sum_{c}
    \min\left[1,\sum_{i=b}^{n} A_{ic}\right]\tau_c .
    \label{eq:block_cost}
\end{equation}

To spend more proposal attempts in cheaper directions, each block $b$ is assigned an
integer oversampling factor, $r_b$. Let $\gamma$ denote the oversampling power. Then,
\begin{equation}
    r_b
    =
    \max\left[
    1,\,
    \left\lfloor
    \left(\frac{C_{\max}}{C_b}\right)^{\gamma}
    \right\rfloor
    \right],
    \quad
    C_{\max}=\max_{1\leq i\leq n} C_i ,
    \label{eq:block_oversampling}
\end{equation}
where $\gamma=0$ gives no additional oversampling and larger $\gamma$ gives more updates to cheaper blocks. During one full proposal cycle, block $b$ appears $r_b d_b$ times. 

\subsubsection{Multi-fidelity architecture}
We build on multilayer architecture with layers $j=0$ (finest) to $J$ (coarsest) each with target $\fullpi j\cdot$.
At layer $j$, the block-$b$ update is a $\pi_j(\cdot)$-reversible move that proposes on the parameter set $\Pk{b}$ drawn according to $\Pk b \propto r_b d_b$,
while holding the frozen coordinates fixed. This ensures that cheaper blocks with larger $r_b$ are selected more often
in expectation. This same parameter set is then passed to all lower fidelity recursive calls and is kept fixed throughout an entire inner proposal step.

\name\ uses the same acceptance rules as the FLARE sampler described in Eq.~\ref{flare-layer-tuning-acceptance}. Since it is a multi-fidelity sampler used within blockwise proposals, 
the frozen complement, $\thetaidxc{b}$, propagates as a conditional through the acceptance ratios. 
For layers $0 \leq j<J$, we initialize the inner chain at $\thetaidx{b}{0}{j+1} = \thetaidx{b}{i}{j}$, then run $M_j$ steps of an MCMC chain.
The final state of this inner chain $\thetaidx{b}{M_j}{j+1}$ 
is used as the proposal, $\thetaidxt{b}{i}{j}$. Because $b$ is fixed for all the layers, a single block choice at the finest layer determines the block
used at every coarse level for that proposal. The proposed endpoint is then accepted at layer $j$ with the ratio,
\begin{equation}
    \mathcal{A}_j = \min\left[
    1, \frac{\pi_{j}(\thetaidxt{b}{i}{j}\mid \thetaidxc{b})
    }{
        \pi_{j}(\thetaidx{b}{i}{j}\mid \thetaidxc{b})
    }
    \cdot
    \frac{
        \pi_{j+1}(\thetaidx{b}{i}{j}\mid \thetaidxc{b})
    }{
        \pi_{j+1}(\thetaidxt{b}{i}{j}\mid \thetaidxc{b})
    }
    \right].
    \label{blockwise_flare_accept_noncoarsest}
\end{equation}

At the coarsest layer $J$ and for a block index $b$, given the current state $\thetaidx{b}{i}{J}$, the proposed endpoint $\thetaidxt{b}{i}{J}$ is accepted with probability 
\begin{equation}
    \mathcal{A}_J = \min\left[1, \frac{\pi_{J}\left(\thetaidxt{b}{i}{J} \mid \thetaidxc{b}\right)} {\pi_{J}(\thetaidx{b}{i}{J} \mid \thetaidxc{b})}
    \right].
    \label{blockwise_coarse_accept}
\end{equation}
Holding the same block fixed throughout the inner subchain ensures that the recursive proposal remains tied to the same speed block. Thus, a block $b$ proposal at the outer layer is generated by inner-layer transitions that use the same block $b$, allowing updates only in block $b$ and the faster blocks that follow it. 
Specifically, \name\ uses global fidelity depth and inner-chain length across blocks.
\name{} is summarized in Algorithm~\ref{alg_blockwise_flare_layer_tuning}. 

\begin{algorithm}[t]
\caption{\name\((\theta^0,N,j,b)\)}
\label{alg_blockwise_flare_layer_tuning}
\begin{algorithmic}
\For{\(i=0,\ldots,N-1\)}
    \If{\(j=J\)}
        \Comment{coarsest layer}
        \State Let \(\mathcal{P}_b\) be parameters of block \(b\) from Eq.~\ref{construct_current_proposal_block_b}
        \State Draw the candidate $\thetaidxt{b}{i}{J}$ from a proposal.
        \State Accept $\thetaidx{b}{i+1}{J} = \thetaidxt{b}{i}{J}$
        with prob.\ $\mathcal{A}_J$ from Eq.~\ref{blockwise_coarse_accept}
        \State Otherwise, reject and set $\thetaidx{b}{i+1}{J} = \thetaidx{b}{i}{J}$

    \Else
        \State 
        $
            \thetaidx{b}{M_j}{j+1} = \text{\small \name} (\thetaidx{b}{i}{j},M_j,j\mkern-1.5mu +\mkern-1.5mu 1,b)
            $

        \State Set $\thetaidxt{b}{i}{j} = \thetaidx{b}{M_j}{j+1}$
        \State Accept $\thetaidx{b}{i+1}{j} = \thetaidxt{b}{i}{j}$ with prob.\ $\mathcal{A}_j$ from Eq.~\ref{blockwise_flare_accept_noncoarsest}
        \State Otherwise, reject and set $\thetaidx{b}{i+1}{j} = \thetaidx{b}{i}{j}$
        \State Update \(\omega_{j+1}\) using Eq.\ref{grad-layer-tuning}
    \EndIf
\EndFor
\State \Return $\thetaidx{b}{N}{j}$ if $j \neq 0$, else $\{\thetaidx{b}{n}{j}\}_{n=1}^{N}$
\end{algorithmic}
\end{algorithm}

\section{Theoretical Guarantees}
\label{theory-section}

We leave condensed versions of the Theorems in this section.
Full proofs and other lemmas are given in Appendix~\ref{app:theory}. For blocks $b=1,\ldots,n$ at the outermost layer $j=0$, the cycle kernel $\Tcycle=\Tkn{0}{n}{r_nd_n}\circ\cdots\circ\Tkn{0}{1}{r_1d_1}$ updates each block $b$ in turn, oversampling it $r_bd_b$ times before moving to the next. A cycle is defined only at the outermost layer since inner layers run chains within whichever block the outermost layer has already selected. We use this fixed-cycle case as the analytically tractable representative for the analysis below, though the sampler's actual block-selection scheme employs a random permutation rather than a fixed order. We assume the following minorization condition holds for the innermost layer $J$: there exists a minorization constant $\xi_J^{(b)}>0$ such that, for all $\thetaidx{b}{0}{J}, \thetaidx{b}{1}{J}$ and all conditioning values $\thetasimc{b}$,
\begin{equation}
    \Tk{J}{b}\bigl(\thetaidx{b}{0}{J} \to \thetaidx{b}{1}{J} \mid \thetasimc{b}\bigr) \geq \xi_J^{(b)} \pi_J \bigl(\thetaidx{b}{1}{J}\mid\thetasimc{b}\bigr).
\end{equation} 

Since the innermost layer is a standard Metropolis-Hastings step, this holds, for example, when the parameter space is compact and the transition kernel's support covers or is larger than the support of the target distribution. Under this assumption, we obtain the following bound on the total variational distance to its stationary distribution. 
\begin{theorem}[Blockwise convergence]
\label{thm:convfinal-main}
For layer $j=0$, $\Tcycle$ is uniformly ergodic and for all $\btheta^0$ and $m\geq1$, writing $k_b:=r_bd_b$ for block $b$'s oversampling count and $\phik b(k_b) = 1-(1-\xizero b)^{k_b}$ with,
\begin{equation}
    \xicycle = \Bigl[\prod_{b=1}^{n-1}\rho_b\Bigr]\prod_{b=1}^n\phik b(k_b),
\end{equation}
\begin{equation}
    \bigl\|(\Tcycle)^{m}(\btheta^0,\cdot)-\fullpi 0\cdot\bigr\|_{\TV}
    \leq (1-\xicycle)^m.
    \label{eq:tvfinal-main}
\end{equation}
$\xizero b\in(0,1]$ is the per-step minorization constant at the outermost layer and $\rho_b$ is the infimum over states of a conditional density ratio, both defined in Appendix~\ref{app:block-wise-section}
\end{theorem}

The proof can be found in Appendix~\ref{app:block-wise-section}. Each $\phik b$ is strictly increasing in $k_b$, so $\xicycle$, and hence the bound in Eq.~\ref{eq:tvfinal-main} is strictly tightened by increasing any block's oversampling count, 
but each additional update of block $b$ costs $C_b$ in wall-clock time.

We choose the schedule maximizing per-cost log-contraction $R(k)=-\ln(1-\xicycle)/C(k)$, where $C(k)=\sum_bC_bk_b$ and $k_b$ is treated as continuous. Let $\bar\xi_b := 1-\xizero{b}$.
\newcommand{\kstar}[1]{k_{#1}^\star}
\begin{theorem}[Cost-optimal oversampling power]
\label{thm:ratio}
Let $k^\star$ maximize $R(k)$, $\xi^\star=\xicycle(k^\star)$, and $\mu=-(1-\xi^\star)\ln(1-\xi^\star)/(\xi^\star C(k^\star))>0$. Writing $\kstar b/\kstar{b'}\approx(C_{b'}/C_b)^\gamma$:
Case 1: if $|\ln\bar\xi_b|\gg\mu C_b$ for every $b$, the ratio is governed by mixing rates, $\kstar b/\kstar{b'}\approx\frac{|\ln\bar\xi_{b'}|L_b}{|\ln\bar\xi_b|L_{b'}}$ with $L_b=\ln\frac{|\ln\bar\xi_b|}{\mu C_b}$.
Case 2: if $\mu C_b\gg|\ln\bar\xi_b|$ for every $b$, then $\kstar b/\kstar{b'}\approx C_{b'}/C_b$ and $\gamma=1$.
\end{theorem}
The proof is in Appendix~\ref{app:cost-optimal-section}. 
Since $\bar\xi_b$ is unknown in closed form, we use $\gamma=0.4$ \citep{TorradoLewis2019ASCL}, which lies in this range and performs best in our CMB ablation (Appendix~\ref{app:oversample-ablation}). We use it as our default throughout the experiments.

\begin{figure*}[htp]
    \centering

    \begin{subfigure}{1\textwidth}
        \centering
        \includegraphics[width=\linewidth]{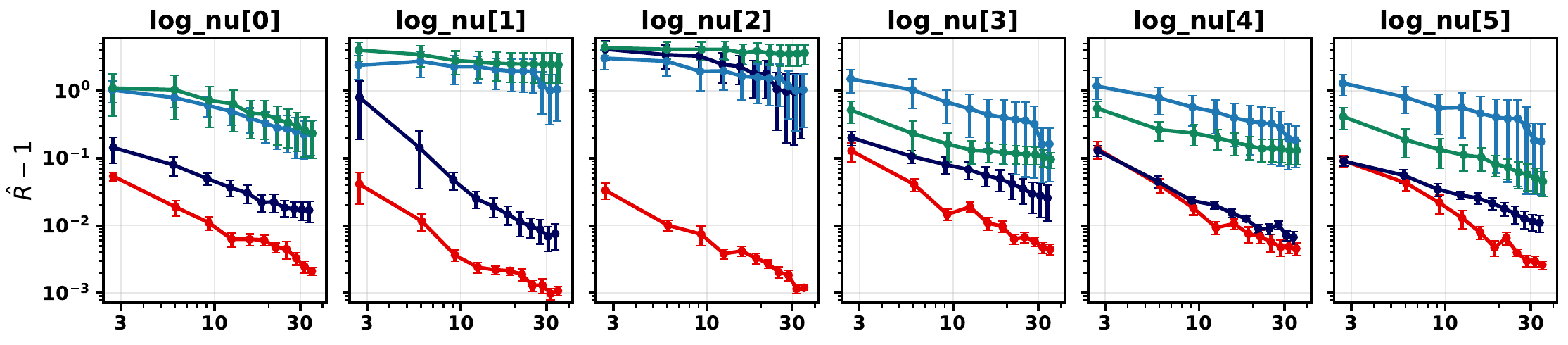}
    \end{subfigure}
    \begin{subfigure}{1\textwidth}
        \centering
        \includegraphics[width=\linewidth]{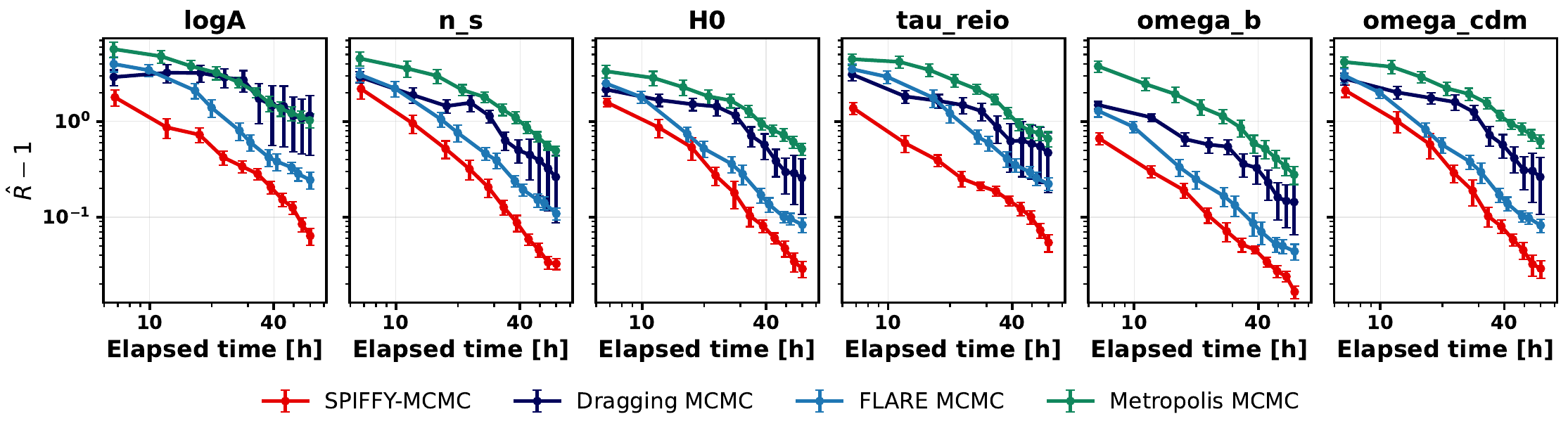}
    \end{subfigure}

    \caption{$\hat{R}-1$ as a function of elapsed time for different sampled parameters in GP regression model (upper row, complete slow parameters are in Fig.~\ref{full_r_vs_time_source_GP}) and cosmological constraints (lower row). The four methods compared are \name\ (red curve), dragging MCMC (dark blue curve), FLARE MCMC (light blue curve), and Metropolis MCMC (green curve). Both the $x$- and $y$-axes are shown on logarithmic scales.}
    \label{rhat_vs_time_all_cdm}
\end{figure*}

\section{Experiments}

We assess sampling efficiency using two standard MCMC diagnostics: effective sample size, ESS \cite{geyer1992practical} , which estimates the number of independent draws a correlated chain is worth (higher is more efficient), and the Gelman-Rubin statistic $\hat{R}$ \citep{gelman1992inference}, which compares between and within-chain variance across multiple chains (values near 1 indicate convergence). Full definitions are in Appendix~\ref{app:diagnostics}.

We compare \name\ to the standard MCMC, dragging MCMC, and FLARE MCMC across three different experiments: Gaussian process regression with a synthetic dataset and two different scientific domains (cosmology and seismology) using ESS and $\hat{R}-1$ metrics as a function of time. We report $\hat{R}-1$ plots in the main paper and the corresponding ESS plots are provided in Appendix~\ref{app:extra-results}. For all three experiments, we perform $10$ independent runs with $4$ chains each 
using a burn-in fraction of $0.3$. The plots report the mean ESS and $\hat{R}-1$ across runs, with error bars indicating standard error of the mean across the different runs.
We align the ESS and $\hat{R}-1$ curves for all four MCMC methods by elapsed wall-clock time which is dominated by likelihood evaluation.
Specifically, for \name, only samples generated during the block $1$ proposal steps are included when plotting ESS and $\hat{R}-1$.

All the experiments are high dimensional and computationally expensive. Standard single-level MCMC methods require several hours to reach convergence, motivating the need for more sample-efficient samplers. For the multi-level component of \name{} and FLARE MCMC, we use a single inner (coarse) fidelity level ($j=1$) with $M=3$ as the number of inner steps. 
This choice is a practical implementation detail rather than a fundamental limitation of the method itself. 
We note that \name\ readily extends to more than one inner fidelity level. \citet{FLAREMCMC} demonstrated the value of $J>1$ coarse approximations for certain problems. 
For most of our experiments, at fidelity $j=1$, the coarse-level likelihood evaluations are already an order of magnitude cheaper than the fine-level evaluations, while remaining a sufficiently accurate approximation that it does not degrade sampling quality. We show the effects of changing $M$ and $J=2$ for the cosmological experiement in the Appendix. 

We also use $\omega_{init}=3$ for the multi-level methods, and this value is adaptive across the samplers. The specific blocks used for each experiment can be found in the Table~\ref{table_params_blocks_combined} below. We adapt the proposal covariance using the adaptive Metropolis scheme \citep{Haario2001}.
Also, we provide an ablation over different choices of oversampling power for the most computationally expensive CMB method in Appendix~\ref{app:oversample-ablation}, comparing sampling efficiency across a range of $\gamma$ values. The main paper reports results only at our chosen setting of $\gamma = 0.4$.

\begin{table*}[t]
\centering
\footnotesize
\renewcommand{\arraystretch}{1.25}
\setlength{\tabcolsep}{6pt}

\begin{tabularx}{\textwidth}{>{\centering\arraybackslash}p{0.045\textwidth}YYY}
\toprule[1.2pt]
\tablehead{Block} &
\tablehead{Gaussian Process Regression} &
\tablehead{Cosmic Microwave Background} &
\tablehead{Seismological Source} \\
\midrule[0.7pt]
\textbf{1} &
\texttt{log\_nu\_\{0--11\}}
\;\paramcount{12}
&
\texttt{logA, n\_s, H0, tau\_reio,}
\texttt{omega\_b, omega\_cdm}
\;\paramcount{6}
&
\texttt{width, length, north/east\_shift, dip,}
\texttt{depth, strike, slip, rake, time,}
\texttt{nucleation\_x/y}
\;\paramcount{12}
\\
\midrule[0.4pt]
\textbf{2} &
\texttt{log\_eta, log\_sigma\_0,}
\texttt{log\_c\_\{1--14\}}
\;\paramcount{16}
&
\texttt{A\_planck}
\;\paramcount{1}
&
\texttt{Laquila\_ascxn\_\{offset, range\_ramp,}
\texttt{azimuth\_ramp\},}
\texttt{Laquila\_dscxn\_\{offset, range\_ramp,}
\texttt{azimuth\_ramp\}, h\_SAR[0--1]}
\;\paramcount{8}
\\
\midrule[0.4pt]
\textbf{3} &
\multicolumn{1}{c}{\textemdash}
&
\texttt{amp\_\{143,217,143x217\},}
\texttt{n\_\{143,217,143x217\},}
\texttt{calTE, calEE}
\;\paramcount{8}
&
\multicolumn{1}{c}{\textemdash}
\\
\bottomrule[1.2pt]
\end{tabularx}
\caption{Parameter blocks used for the Gaussian process regression,
cosmological, and seismological experiments (detailed descriptions are in Table~\ref{table_params_descriptions_cmb_seis}). Blue bracketed numbers
indicate the number of parameters in each block.}
\label{table_params_blocks_combined}
\end{table*}

\subsection{Gaussian Process Regression Model}
\label{sec:gp-experiment}

We evaluate the four samplers on a Gaussian process (GP) regression problem with an explicit fast-slow computational structure, adapted from Neal's GP model \cite{neal2011mcmc}.
Observations $\{({z}_i,y_i)\}_{i=1}^{n}, {z}_i\in\mathbb{R}^{12}$, are generated from a nonlinear function of the first three covariates, and ${z}_4-{z}_9$ are correlated proxies and ${z}_{10}-{z}_{12}$ are noise. We model the response vector using ${y} \sim \mathcal{N} \left({0}, K({\theta}) \right)$, 
where the covariance matrix is $K({\theta}) = \eta^2\Upsilon({\nu}) +\sigma_0^2 I +\Phi C \Phi^{\mathsf T}$, and the last term is an indicator basis covariance component. $C=\operatorname{diag}(c_1,\ldots,c_m)$ to make the problem more complex and high dimensional for a fast-slow parameter setting, using $m=14$ indicator basis functions. Additional details about the data can be found in Appendix~\ref{app:GP-details}. The covariance matrix $\Upsilon$ is
\begin{equation}
\Upsilon_{ij}({\nu}) = a^2+ \exp\!\left[-\sum_{h=1}^{12} \nu_h(z_{ih}-z_{jh})^2 \right] +r^2\delta_{ij},
\label{eq:gp-determination-covariance}
\end{equation}
where $a=1$, $r=0.01$. 
The log likelihood is $\log L =  -\frac{1}{2}\log\det K -\frac{1}{2}{y}^{T}K^{-1}{y} + \mathrm{const.}$
The slow block contains the length-scales that require a fresh eigendecomposition of $\Upsilon$ whenever changed, whose computational cost grows cubically with the number of observations. The fast block contains the kernel amplitude $\eta$, noise scale $\sigma_0$, and the 14 basis-coefficient variables $c_k$ can then be updated cheaply from cached eigenvalues and transformed quantities via the Woodbury identity \cite{woodbury1950inverting}. The blocks of parameters are listed in Table~\ref{table_params_blocks_combined}. We use 1500 observations at full fidelity and 150 at coarse fidelity for \name\ and FLARE MCMC. 
For the full fidelity, the observations are sorted by the first covariate $z_1$ and divided into 14 contiguous groups, with each column of $\Phi_{hi}$ indicating membership in one group. 
The coarse fidelity basis matrix $\Phi_{lo}$ is formed by retaining the rows of $\Phi_{hi}$ corresponding to the selected coarse fidelity observations.

\subsubsection{Results}
Fig.~\ref{rhat_vs_time_all_cdm} (top row) shows mean $\hat{R}-1$ as a function of elapsed time for six representative slow parameters $\log \nu$, with the mean and standard error of the mean taken across runs. 
The remaining slow parameters and ESS results for all slow parameters reported in Appendix~\ref{app:GP-details}. Across all six parameters, 
\name\ is the only method that consistently drives $\hat{R}-1$ below approximately $10^{-2}$, while the baselines' convergence quality varies substantially across different slow parameters. By leveraging two structures, \name\ recovers the block proposal advantage without giving up the cost savings of coarse-level evaluation.  The baselines also show noticeably higher variance across runs, with wide error bars reflecting chains that occasionally stall or fail to converge within the allotted time, while \name's error bars remain comparatively tight across all parameters.

\subsection{Cosmological Constraints from Cosmic Microwave Background}

Cosmological constraints aim to infer the parameters of a cosmological model from observational data. 
In the context of the CMB, the data encode information about the temperature and polarization anisotropies of the early Universe. 
Given a set of cosmological parameters ${\theta}$, a Boltzmann solver predicts theoretical CMB observables, such as the angular power spectra and the lensing potential spectrum.
The likelihood compares the predictions with the observed CMB data.

Cobaya \citep{TorradoLewis2019ASCL, TorradoLewis2021} is a cosmology framework for sampling and modeling which allows exploration of an arbitrary priors and posteriors. The state of the art method for the cosmological framework using Cobaya 
is based on the adaptive fast-slow dragging Metropolis framework of Cosmological Monte Carlo (CosmoMC), which uses the dragging MCMC method \citep{Lewis:2002ah, Neal:2005}. 
The target posterior is evaluated using the Cosmic Linear Anisotropy Solving System (CLASS) proposed by \citet{Lesgourgues:2011re,Blas:2011rf} with four likelihoods: 
low-$\ell$ temperature-only ($\mathcal{L}_{\mathrm{low}\ell\,TT}$),
low-$\ell$ EE polarization-only ($\log \mathcal{L}_{\mathrm{low}\ell\,EE}$), 
the latest native (bundled) python NPIPE \footnote{NPIPE denotes the NERSC Pipeline, the Planck Public Release 4 (PR4) data-processing pipeline.} (PR4) CamSpec high-$\ell$ likelihoods ($\mathcal{L}_{\mathrm{CamSpec}\,TTTEEE}$),
and NPIPE lensing ($\mathcal{L}_{\mathrm{PR4\,lensing}}$). Hence, the posterior has the form (up to a constant):
\begin{align}
\log p(\boldsymbol{\theta}\mid D)
&= \log p(\boldsymbol{\theta})
+ \log \mathcal{L}_{\mathrm{low}\ell\,TT}
+ \log \mathcal{L}_{\mathrm{low}\ell\,EE} \notag \\
&\phantom{=}+ \log \mathcal{L}_{\mathrm{CamSpec}\,TTTEEE}\\
&\phantom{=}+ \log \mathcal{L}_{\mathrm{PR4\,lensing}} \notag
+ \mathrm{const.}
\end{align}
where $\log p(\boldsymbol{\theta})$ denotes the log prior of the sampled parameters. Details about how the 15 parameters are split into blocks are in Table~\ref{table_params_blocks_combined} and Appendix~\ref{app:cmb-details}. 

For \name\ and FLARE MCMC, the finest layer provides the most accurate \textsc{CLASS} theory prediction used in this experiment, and the coarse layer, \(j=1\), uses a cheaper linear theory approximation. Detailed descriptions about all the parameters can also be found in the Table~\ref{table_params_descriptions_cmb_seis}. 

\subsubsection{Results}
Fig.~\ref{rhat_vs_time_all_cdm} (bottom row) shows mean $\hat{R}-1$ as a function of elapsed time, with the mean and standard error of the mean taken across runs, and
mean ESS as a function of time is shown in Fig.~\ref{ess_vs_time_all_cdm} in the appendix. 
\name\ converges faster and reaches higher ESS at fixed elapsed time than all three baselines. The marginalized posterior plots in the Fig.~\ref{cmb_triangle_full_samples} in the appendix shows that \name\ requires approximately $75\,\mathrm{h}$ to reach the same distribution that dragging MCMC takes roughly $180\,\mathrm{h}$ to achieve. Since this experiment is the most computationally expensive, \name's advantage over the two baselines is evident since it inherits dragging's handling of fast nuisance parameters while additionally cutting the cost of the slow-block updates that dominate total runtime in this setting. 

\begin{figure*}[htp!]
    \centering
    \includegraphics[width=1\textwidth]{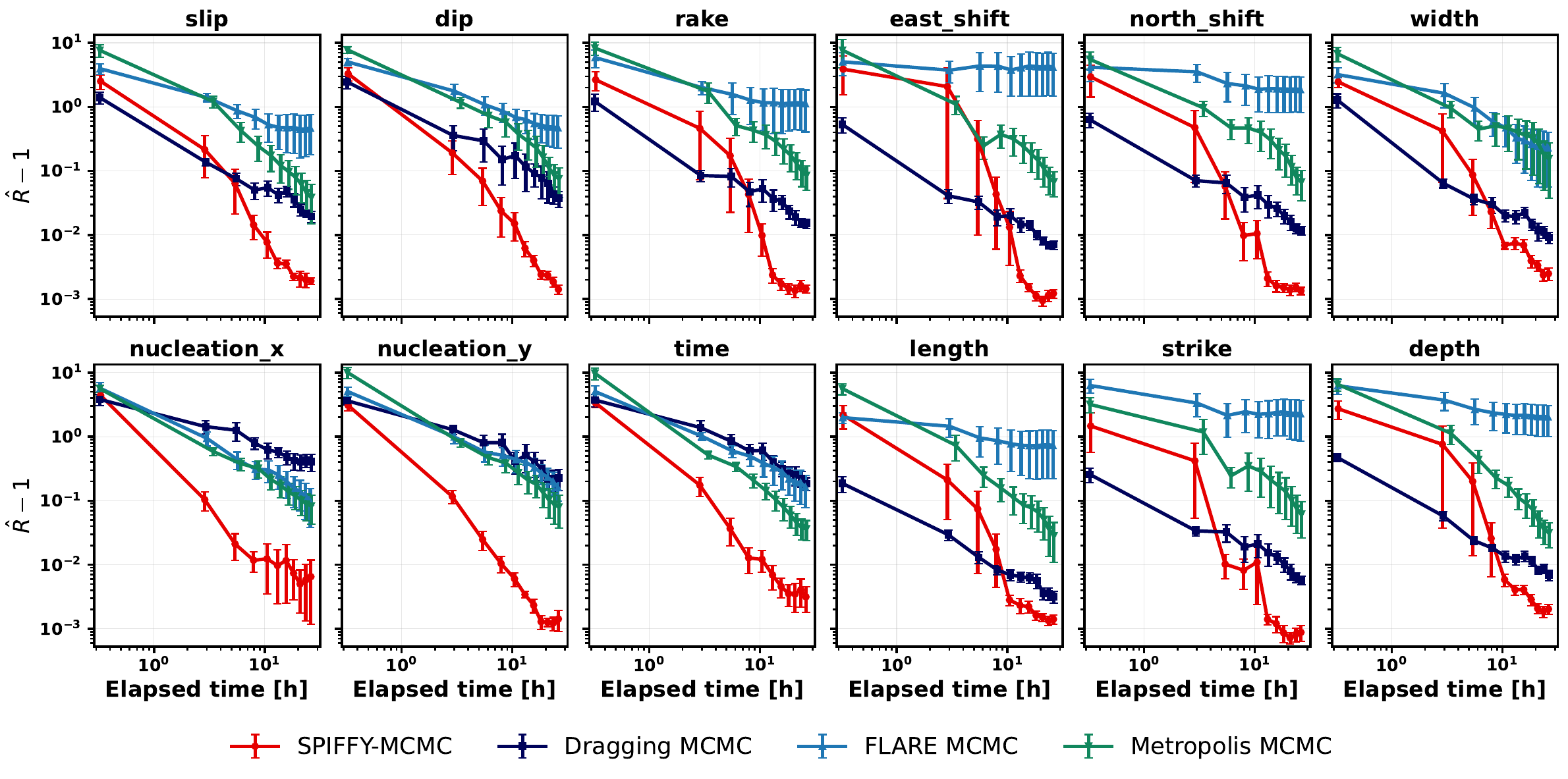}
    \caption{$\hat{R}-1$ as a function of elapsed time for sampled parameters in seismological source. The four methods compared are \name\ (red curve), dragging MCMC (dark blue curve), FLARE MCMC (light blue curve), and Metropolis MCMC (green curve). Both the $x$- and $y$-axes are shown on logarithmic scales.
    }
    \label{r_vs_time_source_seismology}
\end{figure*}
\subsection{Seismological Source from L'Aquila 2009 Earthquake}
Seismological source inference aims to estimate the physical parameters of deformation sources in the Earth's crust, such as earthquakes or subsurface fluid migration. 
These sources can be represented by dislocation models, whose parameters describe the source geometry, location, orientation, and amount of slip. 
Surface observations, including geodetic measurements from Interferometric Synthetic Aperture Radar (InSAR) \cite{MassonnetFeigl1998,BurgmannRosenFielding2000} and Global Navigation Satellite System (GNSS) networks \cite{PrescottDavisSvarc1989,MurrayEtAl2020}, as well as seismic waveforms recorded at seismic stations, provide constraints on these source parameters. The Bayesian Earthquake Analysis Tool (BEAT) \citep{VasyuraBathke2021,VasyuraBathke2020, VasyuraBathke2019, Heimann2019} implement this Bayesian workflow for joint geodetic and seismic source estimation.

We use the rectangular-source model 
for the 2009 L'Aquila earthquake. The goal is to infer the posterior distribution of the
rectangular source parameters from the observed geodetic and seismic data.
The sampled parameters are grouped into a slow source block and a fast nuisance block in Table~\ref{table_params_blocks_combined}.
The slow block contains physical source parameters that change the rectangular-source model and therefore require updating the Green's function based forward prediction. 
The fast block contains geodetic nuisance parameters, including InSAR offset and ramp corrections as well as Synthetic Aperture Radar (SAR) noise-scaling hyperparameters, which modify the likelihood evaluation without changing the source parameters itself. Both geodetic and seismic data are used, so, up to a constant, the posterior can be written as
\begin{equation}
    \log p(\boldsymbol{\theta}\mid D)
    =
    \log p(\boldsymbol{\theta})\,
    + \log\mathcal{L}_{\mathrm{geo}}
    + \log\mathcal{L}_{\mathrm{seis}} + \mathrm{const.}
\end{equation}
where \(p(\boldsymbol{\theta})\) denotes the prior distribution of all sampled parameters. \(\mathcal{L}_{\mathrm{geo}}\) and \(\mathcal{L}_{\mathrm{seis}}\)  denote the geodetic likelihood and seismic likelihood, respectively. The different fidelity levels are constructed by controlling the accuracy and computational cost of the displacement calculation from the source model. A larger decimation factor gives a coarser but faster forward model evaluation, whereas a smaller decimation factor gives a more accurate but more expensive evaluation. 

\subsubsection{Results}

We compute $\hat{R}-1$ as a function of elapsed time, repeating each ten times and reporting the mean and standard error of the mean in Fig.~\ref{r_vs_time_source_seismology}, with mean ESS shown in Fig.~\ref{ess_vs_time_source_seismology} in the appendix. \name\ (red curve) again converges fastest and achieves the largest ESS at fixed elapsed time, with the gain most pronounced for parameters such as nucleation location. 

This experiment also reveals a different balance between the two mechanisms than the CMB case. Here, FLARE's multi-fidelity proposals alone offer a poor improvement over standard MCMC, while dragging performs comparatively well on its own. This is consistent with the cost structure of the seismological source model where unlike the CMB likelihood, the coarse-fidelity proposals are less able to guide moves in the slow source-parameter space. One plausible explanation is that certain nucleation-related parameters are weakly and non-uniquely constrained by observed waveforms with strong inter-parameter trade-offs that standard MCMC can struggle to fully explore, which would make these parameters particularly well-suited to the mixing improvements fast-slow sampling provides.

\section{Summary}

In this work, we introduced \name, a multi-fidelity MCMC method that combines a recursive layered proposal structure with speed-adapted block-wise parameter updates. 
Parameters are partitioned into blocks by computational cost, with each block assigned an oversampling factor based on its relative update cost. A block's index is held fixed throughout the recursive proposal generation, which ties its proposal to the same speed hierarchy across all fidelity layers.
Unlike standard multi-fidelity samplers, which treat all parameters uniformly regardless of cost, and standard fast-slow oversampling schemes, which ignore the approximation structure available from cheaper fidelity levels, \name\ combines both mechanisms within a single proposal. 

We supported this construction with theoretical guarantees on convergence and a cost-optimal oversampling power, and validated \name\ empirically across three scientific inference problems: Gaussian process regression, cosmological parameter estimation, and seismic source inversion. Across these settings, \name\ consistently improved sampling efficiency over the baselines, with its two components contributing differently depending on problem structure. Multi-fidelity proposals dominated where coarse approximations were informative and block-wise partitions dominated where fast-slow coupling was strong. Combining both yielded the largest gains where both effects were present. Together, these results position \name\ as a broadly applicable tool for Bayesian inference problems that couple expensive forward models with cheaper nuisance-parameter settings. 

\section*{Acknowledgements}
This work was supported by NSF grant IIS-2435579.  SB, CS, and HGE acknowledge additional support from grant 63667 from the John Templeton Foundation.

\bibliography{aaai2027}

\newpage
\appendix

\renewcommand{\thetheorem}{A.\arabic{theorem}}
\renewcommand{\thelemma}{A.\arabic{lemma}}
\setcounter{theorem}{0}
\setcounter{lemma}{0}

\section{Theoretical Guarantees}
\label{app:theory}
In this section, we prove that \name\ converges uniformly and provide a convergence rate. We also show an analytical the cost-optimal oversampling power that lines up with the power rule used previously in Cobaya's original paper \citep{TorradoLewis2021} and described in Equation \ref{eq:block_oversampling}. 
The argument proceeds in two stages: we first build up from a single-block minorization induction and a layer-wise recursion across fidelity levels and then establish a whole-space minorization for one complete cycle through all $n$ blocks, which yields uniform ergodicity and a geometric convergence rate. We then use this rate to solve for the oversampling schedule that maximizes convergence per unit cost. 

\subsection{Layer-wise minorization}
\label{app:layer-min-section}
In this section, we prove the lemmas and theorems in the main paper. 
The two lemmas below are the block versions of the single-chain minorization
induction and different layer recursion. Each is proved exactly as in the
no-blocks-single-chain method in the FLARE paper, carrying the frozen complement $\comp b$ through. 
For $b=1$ the complement is empty and the statements match up with the
single-chain ones from the original FLARE paper. 

\begin{definition}
    Define the single-step block-$b$ kernel at layer $j$: $\Tk{j}{b}\bigl(\cdot \to \cdot \mid \thetasimc{b} \bigr)$, is a $\pi_{j}(\cdot)$-reversible update that proposes on $\Pk b$ with
$\comp b$ frozen. We define its $r$-step oversampling kernel as
\begin{equation}
    \Tkn{j}{b}{r}\bigl(\cdot \to \cdot \mid \thetasimc{b} \bigr) = \Tk{j}{b}\bigl(\cdot \to \cdot \mid \thetasimc{b} \bigr)^r.
\end{equation}

\end{definition}

\begin{lemma}[Blockwise minorization induction]
\label{lem:mininduction-append}
Fix a layer $j$, a block $b$, and a complement value $\thetasimc{b}$. If a single step minorization
\begin{equation}
    \Tk{j}{b}\bigl(\thetasim{b}^0 \to \thetasim{b}^1 \mid \thetasimc{b}\bigr) \geq \xijk{b} \pi_j \bigl(\thetasim{b}^1\mid\thetasimc{b}\bigr).
    \label{eq:assume}
\end{equation} holds. Then, for every $r\geq1$,
\begin{align*}
    &\Tkn{j}{b}{r}\bigl(\thetasim{b}^0 \to \thetasim{b}^r \mid \thetasimc{b}\bigr)\\
    & \geq \bigl(1-(1-\xijk{b})^{r}\bigr) \pi_j \bigl(\thetasim{b}^r\mid\thetasimc{b}\bigr)\\
    &= \phik b(r) \pi_j \bigl(\thetasim{b}^r\mid\thetasimc{b}\bigr).\end{align*}
\end{lemma}

\begin{proof}
Hold $\thetasimc{b}$ fixed and write $\mu:=\pi_j(\cdot\mid\thetasimc{b})$; therefore, $\Tk{j}{b}(\cdot\to\cdot\mid\thetasimc{b})\geq\xijk{b} \mu$. We argue by induction on $r$. The base case $r=1$ is Eq.\ref{eq:assume} itself, since $1-(1-\xijk{b})^1=\xijk{b}$.

Suppose the bound holds at step $r$, so that
\begin{align*}
    \Tkn{j}{b}{r}\bigl(\thetasim{b}^0 \to \thetasim{b}^r \mid \thetasimc{b}\bigr) =
    &\phi^r\,\mu(\thetasim{b}^r)\\
    &+(1-\phi^r)\,\resid j{\thetasim{b}^r}{\thetasim{b}^0},
\end{align*}
where $\phi^r =1-(1-\xijk{b})^r$ and $\resid j{\cdot}{\thetasim{b}^0}:=\bigl(\Tkn{j}{b}{r}\bigl(\thetasim{b}^0\to\cdot\mid\thetasimc{b}\bigr)-\phi^r\mu\bigr)/(1-\phi^r)$ is a residual probability density; this is nonnegative by the induction hypothesis, and of mass equals one since $\Tkn{j}{b}{r}\bigl(\thetasim{b}^0\to\cdot\mid\thetasimc{b}\bigr)$ integrates to one and $\phi^r\mu$ integrates to $\phi^r$. Writing one further step and splitting the integral over the two terms of this mixture,
\begin{align*}
    &\Tkn{j}{b}{r+1}\bigl(\thetasim{b}^0 \to \thetasim{b}^{r+1} \mid \thetasimc{b}\bigr)\\
    &= \int \Tkn{j}{b}{r}\bigl(\thetasim{b}^0 \to \thetasim{b}^r \mid \thetasimc{b}\bigr)\,
       \Tk{j}{b}\bigl(\thetasim{b}^r \to \thetasim{b}^{r+1} \mid \thetasimc{b}\bigr)\, d\thetasim{b}^r \\
    &= \phi^r \int \mu(\thetasim{b}^r)\,
       \Tk{j}{b}\bigl(\thetasim{b}^r \to \thetasim{b}^{r+1} \mid \thetasimc{b}\bigr)\, d\thetasim{b}^r \\
    &\quad{}+ (1-\phi^r) \int \resid j{\thetasim{b}^r}{\thetasim{b}^0}\,
       \Tk{j}{b}\bigl(\thetasim{b}^r \to \thetasim{b}^{r+1} \mid \thetasimc{b}\bigr)\, d\thetasim{b}^r.
\end{align*}
The first integral is $\mu \Tk{j}{b}(\cdot\to\cdot\mid\thetasimc{b})$ evaluated at $\thetasim{b}^{r+1}$, which equals $\mu(\thetasim{b}^{r+1})$ by stationarity of $\mu$ under the block-$b$ kernel. For the second, applying $\Tk{j}{b}(\cdot\to\cdot\mid\thetasimc{b})\geq\xijk{b}\mu$ pointwise and using $\int\resid j{\cdot}{\cdot}=1$ gives a lower bound of $(1-\xijk{b})^r\,\xijk{b}\,\mu(\thetasim{b}^{r+1})$. Together,
\begin{align*}
    \Tkn{j}{b}{r+1}\bigl(\thetasim{b}^0 \to &\thetasim{b}^{r+1} \mid \thetasimc{b}\bigr)\\
    & \geq \phi^r \mu(\thetasim{b}^{r+1})
        + (1-\xijk{b})^r \xijk{b} \mu(\thetasim{b}^{r+1}).
\end{align*}
Since $\phi^r+(1-\xijk{b})^r\xijk{b}=1-(1-\xijk{b})^{r+1}$, this is exactly the bound at $r+1$, completing the induction.
\end{proof}

For block $1$ ($\thetasimc{1}$ trivially empty, and $\mu=\fullpi j\cdot$) this is the single-chain minorization induction, with $r$ in place of the inner-chain length.

Lemma~\ref{lem:mininduction-append} shows that repeating a single-layer kernel $r$ times amplifies a one-step minorization into an $r$-step one. The next step is to relate the minorization constants across different layers: since each layer-$j$ proposal is itself generated by running the layer-$(j{+}1)$ chain for $\Mj$ steps, we can use Lemma~\ref{lem:mininduction-append} at the inner layer to bound the minorization constant at the outer layer.

We assume throughout the following single-step minorization holds at the innermost layer $J$, uniformly over all states and conditioning values: there exists $\xi_J^{(b)}>0$ such that, for all $\thetaidx{b}{0}{J},\thetaidx{b}{1}{J}$ and all conditioning values $\thetasimc{b}$,
\begin{equation}
    \Tk{J}{b}\bigl(\thetaidx{b}{0}{J} \to \thetaidx{b}{1}{J} \mid \thetasimc{b}\bigr) \geq \xi_J^{(b)} \pi_J \bigl(\thetaidx{b}{1}{J}\mid\thetasimc{b}\bigr).
    \label{eq:innermost-assume-append}
\end{equation}

\begin{lemma}[Layer-wise recursion]
\label{lem:layers}
Suppose the single step minorization assumption~\ref{eq:innermost-assume-append} for the inner most layer $J$  
holds with $\xi_J^{(b)}>0$. Then, with the block-conditional density ratio
\begin{equation*}
    \rhok{b}(\btheta)=\frac{\pi_{j+1}(\thetaidx{b}{i+1}{j}\mid\thetasimc{b})}{\pi_j(\thetaidx{b}{i+1}{j}\mid\thetasimc{b})},
\end{equation*}
and $ \xijk{b} =\bigl(1-(1-\xi_{j+1}^{(b)})^{\Mj}\bigr)\,\min\limits_{\btheta}\rhok{b}(\btheta)$
at every $j<J$,
\begin{equation*}
    \Tk{j}{b}\bigl(\thetaidx{b}{i}{j} \to \thetaidx{b}{i+1}{j} \mid \thetasimc{b}\bigr) \geq \xijk{b} \pi_j \bigl(\thetaidx{b}{i+1}{j}\mid\thetasimc{b}\bigr).
\end{equation*}
\end{lemma}

\begin{proof}
Fix $b$ and $\thetasimc{b}$. The layer-$j$ proposal is the endpoint of the inner layer-$(j{+}1)$ chain run for $\Mj$ steps from $\thetaidx{b}{0}{j+1}=\thetaidx{b}{i}{j}$; write it as
\begin{equation*}
    \thetaidxt{b}{i+1}{j} := \thetaidx{b}{\Mj}{j+1}
\end{equation*}
before acceptance. Writing the acceptance probability,
\begin{align*}
    &\Tk{j}{b}\bigl(\thetaidx{b}{i}{j} \to \thetaidx{b}{i+1}{j} \mid \thetasimc{b}\bigr)\\
    &\geq \Accept{\btheta^i}{\btheta^{i+1}}
          \fullprop j{\thetaidxt{b}{i+1}{j}}{\btheta^i} \\
    &= \Accept{\btheta^i}{\btheta^{i+1}} 
      \Tkn{j+1}{b}{\Mj}\bigl(\thetaidx{b}{0}{j+1} \to \thetaidx{b}{\Mj}{j+1} \mid \thetasimc{b}\bigr) \\
    &\geq \Accept{\btheta^i}{\btheta^{i+1}} 
      \bigl(1-(1-\xi_{j+1}^{(b)})^{\Mj}\bigr) 
      \pi_{j+1} \bigl(\thetaidx{b}{\Mj}{j+1}\mid\thetasimc{b}\bigr),
\end{align*}
where the last step is Lemma~\ref{lem:mininduction-append} applied at layer $j+1$ with $r=\Mj$, and we use $\thetaidx{b}{\Mj}{j+1}=\thetaidxt{b}{i+1}{j}=\thetaidx{b}{i+1}{j}$ to identify the two chains' endpoints. The acceptance ratio, with the frozen complement canceling inside each layer, is
$\Accept{\btheta^i}{\btheta^{i+1}}=\min \bigl[1,\rhok{b}(\btheta^i)/\rhok{b}(\btheta^{i+1})\bigr]$.
We write $\Phi_b=1-(1-\xi_{j+1}^{(b)})^{\Mj}$ for the minorization constant, and substitute
$\pi_{j+1}(\thetaidx{b}{i+1}{j}\mid\thetasimc{b})=\rhok{b}(\btheta^{i+1}) \pi_j(\thetaidx{b}{i+1}{j}\mid\thetasimc{b})$ so that the acceptance and the ratio combine via $\min(1,x/y)\,y=\min(x,y)$:
\begin{align*}
    &\Tk{j}{b}\bigl(\thetaidx{b}{i}{j} \to \thetaidx{b}{i+1}{j} \mid \thetasimc{b}\bigr)\\
    &\geq \Phi_b \min \bigl[\rhok{b}(\btheta^{i+1}),\rhok{b}(\btheta^i)\bigr]
          \pi_j \bigl(\thetaidx{b}{i+1}{j}\mid\thetasimc{b}\bigr) \\
    &\geq \Phi_b \min_{\btheta}\rhok{b}(\btheta)
          \pi_j \bigl(\thetaidx{b}{i+1}{j}\mid\thetasimc{b}\bigr) = \xijk{b} \pi_j \bigl(\thetaidx{b}{i+1}{j}\mid\thetasimc{b}\bigr),
\end{align*}
where the second inequality replaces $\min[\rhok{b}(\btheta^{i+1}),\rhok{b}(\btheta^i)]$ by its global infimum over $\btheta$, which is uniform in the starting
point $\btheta^i$.
\end{proof}

Lemma~\ref{lem:layers} gives a minorization constant $\xijk{b}$ for a single block $b$ at layer $j$, expressed recursively in terms of the innermost layer $J$. To establish convergence of the full sampler, however, we need a minorization bound for one entire cycle through all $n$ blocks, since it is the cycle, not a single block update, that leaves the full-dimensional target $\fullpi j\cdot$ invariant.

Through out the recursion above, $\thetasimc{b}$ denotes the complement's value at the outermost layer $j=0$ since inner layers only run chains on the block selected by the outermost layer. The complement is never itself represented at any layer $j>0$, and is held fixed at all the layers nested within. A consequence is that a cycle through all $n$ blocks is only ever assembled at the outermost layer $j=0$: at any inner layer $j>0$, the sampler is confined to a single, already-selected block. The results below are accordingly stated for $j=0$ only; Lemma~\ref{lem:layers} above is what supplies each block's layer-$0$ minorization constant $\xi_0^{(b)}$ (written $\xijk b$ with $j=0$) from the innermost-layer assumption.

\subsection{Block-wise minorization}
\label{app:block-wise-section}
Through out this section, blocks $1, \ldots, n$ are assumed to form a fixed partition of the parameter vector into a disjoint, non-overlapping components, unlike nested parameter sets used in the paper. 
All results in the section concern the outermost layer $j=0$, so we ignore the layer index accordingly. 

We first derive a two-block case and then introduce a general $n$-block case. For each block, write $k_A := r_Ad_A$ and $k_B := r_Bd_B$
for its oversampling count (proposals times block dimension).

\begin{lemma}[Two-block minorization]
    \label{lem:twoblock-append}
    For the outermost layer $j=0$ and two blocks $A,B$ with oversampling counts $k_A, k_B \geq 1$. Suppose
    \begin{align}
        \label{eqn:single-step}
        \Tk{0}{A}\bigl((\thetasim A,\thetasim B)\to(\thetasim A',\thetasim B)\bigr)
        &\geq \xizero{A} \pi_0\bigl(\thetasim A'\mid\thetasim B\bigr), \nonumber \\
        \Tk{0}{B}\bigl((\thetasim A',\thetasim B)\to(\thetasim A',\thetasim B')\bigr)
        &\geq \xizero{B} \pi_0\bigl(\thetasim B'\mid\thetasim A'\bigr).
    \end{align}
    Let 
    \begin{equation}
        \Tcycle = \underbrace{\Tk{0}{B}\circ\cdots\circ\Tk{0}{B}}_{k_B}
        \circ \underbrace{\Tk{0}{A}\circ\cdots\circ\Tk{0}{A}}_{k_A}.
        \label{eq:Tcycexplicit}
    \end{equation}
    Then with $\xi_{AB} = \phik A(k_A) \phik B(k_B) \rho,$
    \begin{equation}
        \Tcycle(\btheta\to\btheta') \geq \xi_{AB} \fullpi 0{\btheta'},
        \label{eq:xiAB2}
    \end{equation}
    where $\phik A(k_A)=1-(1-\xizero A)^{k_A}$, $\phik B(k_B)=1-(1-\xizero B)^{k_B}$, and $\rho=\min_{\thetasim A,\thetasim B}\rho_{AB}(\thetasim A,\thetasim B)>0$
    with $\rho_{AB}=\pi_0(\thetasim A',\thetasim B)/[\pi_0(\thetasim A')\pi_0(\thetasim B)]$.
\end{lemma}

\begin{proof}
By Lemma~\ref{lem:mininduction-append} applied to the single-step
minorization $\Tk{0}{A}\bigl((\thetasim A,\thetasim B)\to(\thetasim A',\thetasim B)\bigr)\geq\xizero{A}\pi_j(\thetasim A'\mid\thetasim B)$
with $r=k_A$, and writing $\thetasim A^{(k_A)}=\thetasim A'$ for the value after all $k_A$ steps,
\begin{equation}
    \begin{split}
    \underbrace{\Tk{0}{A}\circ\cdots\circ\Tk{0}{A}}_{k_A}
    \bigl(\thetasim A^{(0)}\to\thetasim A'\mid\thetasim B\bigr) \\
    \geq \phik A(k_A)\,\pi_0\bigl(\thetasim A'\mid\thetasim B\bigr),
    \end{split}
    \label{eq:TArfinal}
\end{equation}
with $\phik A(k_A)=1-(1-\xizero A)^{k_A}$. Applying Lemma~\ref{lem:mininduction-append} again, now to the single-step minorization $\Tk{0}{B}\bigl((\thetasim A',\thetasim B)\to(\thetasim A',\thetasim B')\bigr)\geq\xizero{B}\pi_0(\thetasim B'\mid\thetasim A')$ with $r=k_B$ and $\thetasim A'$ held fixed,
\begin{equation}
    \begin{split}
    \underbrace{\Tk{0}{B}\circ\cdots\circ\Tk{0}{B}}_{k_B}
    \bigl(\thetasim B^{(0)}\to\thetasim B'\mid\thetasim A'\bigr) \\
    \geq \phik B(k_B)\,\pi_0\bigl(\thetasim B'\mid\thetasim A'\bigr),
    \end{split}
    \label{eq:TBrfinal}
\end{equation}
with $\phik B(k_B)=1-(1-\xizero B)^{k_B}$. Composing Eq.~\eqref{eq:TArfinal} and Eq.~\eqref{eq:TBrfinal} in the order they are applied in Eq.~\eqref{eq:Tcycexplicit},
\begin{equation}
    \begin{split}
    \Tcycle(\cdot\to\cdot) \geq &
    \phik A(k_A)\,\phik B(k_B)\, \\
    &\times\pi_0\bigl(\thetasim A'\mid\thetasim B\bigr) \pi_0\bigl(\thetasim B'\mid\thetasim A'\bigr).
    \end{split}
    \label{eq:Tcycraw}
\end{equation}
The conditional $\pi_0(\thetasim A'\mid\thetasim B)$ is conditioned on the value $\thetasim B$, not yet updated when block $A$ moves. Define the ratio
\begin{equation}
    \rho_{AB} = \frac{\pi_0\bigl(\thetasim A'\mid\thetasim B\bigr)}{\pi_0(\thetasim A')} = \frac{\pi_0\bigl(\thetasim A',\thetasim B\bigr)}{\pi_0(\thetasim A')\pi_0(\thetasim B)},
    \label{eq:rhoAB2}
\end{equation}
so that $\pi_0(\thetasim A'\mid\thetasim B)=\rho_{AB}\,\pi_0(\thetasim A')$; substituting into Eq.~\eqref{eq:Tcycraw},
\begin{align*}
    \Tcycle &\geq \phik A(k_A)\phik B(k_B) \rho_{AB} \pi_0(\thetasim A') \pi_0\bigl(\thetasim B'\mid\thetasim A'\bigr)\\
    &= \phik A(k_A)\phik B(k_B) \rho_{AB} \fullpi 0{\btheta'}.
\end{align*}
Note $\rho_{AB}$ is symmetric in $A,B$: an identical computation for the reverse order, updating $B$ first and then $A$, gives $\rho_{BA}$ with $\thetasim A,\thetasim B$ swapped throughout, and $\rho_{AB}=\rho_{BA}$.
Replacing $\rho_{AB}$ by its global infimum
\begin{equation}
    \rho=\min_{\thetasim A,\thetasim B}\rho_{AB}(\thetasim A,\thetasim B)>0, 
\end{equation}
which is uniform in $\btheta$, proves the lemma. 
\end{proof}

\subsubsection{General $n$ blocks}
To generalize the above to $n$ blocks, each new block contributes exactly one factor of $\phi(r)$ for its own oversampling and exactly one new conditioning ratio of the joint block and the not updated complement. We write this as a proof by induction over blocks $1, \ldots b-1$, each costing one factor $\phik b(k_b)$ and one factor $\rho_b$. 

\begin{lemma}[Cycle minorization]
\label{lem:cyclemin-append}
    For the outermost layer $j=0$. For blocks $b=1, \ldots, n$, under the single-step minorization
    \begin{equation}
        \Tk{0}{b}\bigl(\thetasim{b}\to\thetasim{b}'\mid\thetasimc{b}\bigr) \geq \xizero{b} \pi_0\bigl(\thetasim{b}'\mid\thetasimc{b}\bigr), 
    \end{equation}
    let for $\rho_b > 0$,
    \begin{equation}
    \rho_b = \frac{\pi_0\bigl(\thetasim{1:b}'\mid\thetasim{b+1:n}\bigr)} {\pi_0\bigl(\thetasim{1:b}'\bigr)}. 
    \label{eq:rhobfinal}
\end{equation}
Then for the cycle kernel $\Tcycle=\Tkn{0}{n}{r_nd_n}\circ\cdots\circ\Tkn{0}{1}{r_1d_1}$, for all $\btheta$, $r_1,\ldots,r_n\geq1$, with $k_b:=r_bd_b$ and 
\begin{equation}
    \xicycle = \Bigl[\prod_{b=1}^{n-1}\rho_b\Bigr]\prod_{b=1}^n\phik b(k_b), \quad \phik b(k_b) = 1-\bigl(1-\xizero b\bigr)^{k_b},
    \label{eq:xicycle-append}
\end{equation}
we have
\begin{equation}
    \Tcycle(\btheta\to\btheta') \geq \xicycle \fullpi 0{\btheta'}.    
    \label{eq:cyclebound-append}
\end{equation}
\end{lemma}

\begin{proof}
    We prove this using induction on $n$. 
    Base case $n=2$ is Eq.~\eqref{eq:xiAB2} from Lemma~\ref{lem:twoblock-append} exactly, with $\rho_1=\rho_{AB}$. Assume Eq.~\eqref{eq:cyclebound-append} holds for $n-1$ blocks, so that with $\thetasim n$ held fixed  at any value (block $n$ enters only as an additional frozen conditioning variable during the first $n-1$ stages, and each $\xizero{b}, b<n$, holds uniformly in any such fixed value), 
    \begin{align*}
        \Tkn{0}{n-1}{r_{n-1}d_{n-1}}\circ\cdots\circ\Tkn{0}{1}{r_1d_1}
        \bigl(\thetasim{1:n-1}\to\thetasim{1:n-1}'\mid\thetasim n\bigr) \\
        \geq \Bigl[\prod_{b=1}^{n-2}\rho_b\Bigr]\Bigl[\prod_{b=1}^{n-1}\phik b(k_b)\Bigr]
        \pi_0\bigl(\thetasim{1:n-1}'\mid\thetasim n\bigr).
    \end{align*}

Writing the final stage with $k_n$ steps, $\Tkn{0}{n}{k_n}\bigl(\thetasim n\to\thetasim n'\mid\thetasim{1:n-1}'\bigr) \geq\phik n(k_n) \pi_0(\thetasim n'\mid\thetasim{1:n-1}')$ (Lemma~\ref{lem:mininduction-append}):
\begin{align*}
    \Tcycle(\btheta\to\btheta') \geq \Bigl[\prod_{b=1}^{n-2}\rho_b\Bigr]\Bigl[\prod_{b=1}^{n-1}\phik b(k_b)\Bigr]\phik n(k_n) \\
    \pi_0\bigl(\thetasim{1:n-1}'\mid\thetasim n\bigr) \pi_0\bigl(\thetasim n'\mid\thetasim{1:n-1}'\bigr).
\end{align*}
By Eq.~\eqref{eq:rhobfinal} at $b=n-1$, we have $\pi_0(\thetasim{1:n-1}'\mid\thetasim n)=\rho_{n-1}\,\pi_0(\thetasim{1:n-1}')$, uniformly in $\thetasim n$. Substituting,
\begin{align*}
    \Tcycle(\btheta\to\btheta') \geq \Bigl[\prod_{b=1}^{n-1}\rho_b\Bigr]\Bigl[\prod_{b=1}^n\phik b(k_b)\Bigr] \\
    \pi_0\bigl(\thetasim{1:n-1}'\bigr) \pi_0\bigl(\thetasim n'\mid\thetasim{1:n-1}'\bigr).
\end{align*}
The remaining product is the chain-rule decomposition of the full target, $\pi_0(\thetasim{1:n-1}') \pi_0(\thetasim n'\mid\thetasim{1:n-1}')=\fullpi 0{\btheta'}$, completing the induction and giving Eq.~\eqref{eq:cyclebound-append}.

\end{proof}

\begin{theorem}[Blockwise convergence of \Cref{thm:convfinal-main}]
\label{thm:convfinal-append}
For layer $j=0$, $\Tcycle$ is uniformly ergodic and for all $\btheta^0$ and $m\geq1$, writing $k_b:=r_bd_b$ for block $b$'s oversampling count and $\phik b(k_b) = 1-(1-\xizero b)^{k_b}$ with,
\begin{equation}
    \xicycle = \Bigl[\prod_{b=1}^{n-1}\rho_b\Bigr]\prod_{b=1}^n\phik b(k_b),
\end{equation}
\begin{equation}
    \bigl\|(\Tcycle)^{m}(\btheta^0,\cdot)-\fullpi j\cdot\bigr\|_{\TV}
    \leq (1-\xicycle)^m,
    \label{eq:tvfinal-append}
\end{equation}
\end{theorem}

\begin{proof}
$\Tcycle$ is a composition of $\fullpi 0\cdot$-invariant kernels, hence itself $\fullpi 0\cdot$-invariant. Lemma~\ref{lem:cyclemin-append} gives the whole-space minorization $\Tcycle(\btheta\to\cdot)\geq\xicycle\,\fullpi 0\cdot$ with $\xicycle>0$; a whole-space minorization against the stationary measure yields uniform ergodicity together with the geometric TV bound of \citet{RobertsRosenthal2004}, and invariance identifies the limit as $\fullpi 0\cdot$. 
\end{proof}

We note that the sampler's actual block-selection scheme is a random permutation rather than a fixed cycle order. The result above is proved for the fixed-order case, which we take as the representative and analytically tractable instance.

\subsection{Cost-optimal Oversampling Power}
\label{app:cost-optimal-section}
 Lemma~\ref{lem:cyclemin-append} shows that one cycle of the sampler satisfies a whole space minorization $\Tcycle(\btheta\to\cdot)\geq \xicycle \fullpi 0\cdot$, and Theorem~\ref{thm:convfinal-append} gives a total-variation bound $\|(\Tcycle)^m(\btheta^0,\cdot)-\fullpi 0\cdot\|_{\TV}\leq(1-\xicycle)^m$. A larger $\xicycle$ therefore means the sampler converges in fewer cycles; since increasing any oversampling count $r_bd_b$ strictly increases $\xicycle$, simply oversampling every block as much as possible would always improve the bound. In practice, however, each additional update of block $b$ costs $C_b$ in wall-clock time. In the section below, we characterize the schedule that gets the most convergence per unit time of computation by maximizing the per-cost log-contraction.

For $n$ blocks, write $k_b=r_bd_b$ and define $\bar\xi_b := 1-\xizero{b}\in[0,1)$, so that $\phik b(k_b)=1-\bar\xi_b^{k_b}$. By Lemma~\ref{lem:cyclemin-append}, $\xicycle=\bigl[\prod_{b=1}^{n-1}\rho_b\bigr]\prod_{b=1}^n\phik b(k_b)$, and one cycle costs $C(k)=\sum_{b=1}^nC_bk_b$.

Across $l$ cycles, the bound contracts by the factor $(1-\xicycle)^l$ and the cost is multiplied by $l$, so the log-contraction per unit cost is $-\ln(1-\xicycle)/C(k)$, independent of $l$. Therefore, we maximize
\begin{align}
    R(k) &= \frac{-\ln\bigl(1-\xicycle\bigr)}{C(k)} \nonumber \\
    &= \frac{-\ln\Bigl(1-\bigl[\prod_{b=1}^{n-1}\rho_b\bigr]\prod_{b=1}^n\bigl(1-\bar\xi_b^{k_b}\bigr)\Bigr)}{\sum_{b=1}^nC_bk_b}.
    \label{eq:Wndef}
\end{align}

\begin{theorem}[Cost-optimal oversampling power of \Cref{thm:ratio}]
    Let $k^\star=(k^\star_1, \cdots, k^\star_n)$ maximize $R(k)$ as in Eq.~\ref{eq:Wndef}, with every $\kstar b$ interior, write $\xi^\star=\xicycle(k^\star)$, and let
    \begin{equation*}
        \mu = \frac{-(1-\xi^\star)\ln(1-\xi^\star)}{\xi^\star\,C(k^\star)} > 0.
    \end{equation*}
    Suppose $\bar\xi_b \in (0,1), C_b > 0$ for every block $b$. Writing ratios as a power law, $\kstar{b}/\kstar{b'} \approx (C_{b'}/C_b)^\gamma$:
    \begin{enumerate}
        \item Assume $|\ln\bar\xi_b| \gg \mu C_b$, i.e.\ the blocks' mixing rates dominate their cost weights at the optimum. Then for any two blocks $b, b'$,
        \begin{equation}
            \frac{\kstar{b}}{\kstar{b'}} \approx \frac{|\ln\bar\xi_{b'}|}{|\ln\bar\xi_b|}\cdot\frac{L_b}{L_{b'}},
            \qquad L_b := \ln\frac{|\ln\bar\xi_b|}{\mu C_b},
        \end{equation}
        so the allocation is governed by the mixing rates, and the costs enter only through the logarithmic factors $L_b$. The corresponding exponent is
        \begin{equation}
            \gamma = \frac{\bigl(\ln|\ln\bar\xi_{b'}| - \ln|\ln\bar\xi_b|\bigr) + \bigl(\ln L_b - \ln L_{b'}\bigr)}{\ln C_{b'} - \ln C_b}.
            \label{eq:gammax}
        \end{equation}
        \item Assume $\mu C_b \gg |\ln\bar\xi_b|$, i.e.\ each block's cost dominates its mixing rate. Then for any two blocks $b, b'$, independent of $\bar\xi_b,\bar\xi_{b'}$,
        \begin{equation}
            \frac{\kstar b}{\kstar{b'}} \approx \frac{C_{b'}}{C_b},
        \end{equation}
        and $\gamma = 1$.
    \end{enumerate}
    \label{them:ratio-append}
\end{theorem}

\begin{proof}
At the maximum, the partial derivative of $R$ with respect to each $k_b$ must equal zero. Since only the $b$-th factor of $\xicycle$ depends on $k_b$,
\begin{align*}
    \frac{\partial\ln\xicycle}{\partial k_b} &= \frac{-\bar\xi_b^{k_b}\ln\bar\xi_b}{1-\bar\xi_b^{k_b}}, \\
    \frac{\partial}{\partial k_b}\Bigl[-\ln(1-\xicycle)\Bigr] &= \frac{\xicycle}{1-\xicycle}\cdot\frac{-\bar\xi_b^{k_b}\ln\bar\xi_b}{1-\bar\xi_b^{k_b}}.
\end{align*}
Applying the quotient rule to Eq.~\eqref{eq:Wndef} and setting the numerator to zero
\begin{equation}
    \frac{-\bar\xi_b^{\kstar b}\ln\bar\xi_b}{C_b \bigl(1 - \bar\xi_b^{\kstar b}\bigr)} = \frac{-(1-\xi^\star)\ln(1-\xi^\star)}{\xi^\star\,C(k^\star)} = \mu.
    \label{eq:exactcond}
\end{equation}
The left-hand side is positive since $\ln\bar\xi_b<0$, and so is $\mu$, since $0<\xi^\star<1$.
Writing $u=\bar\xi_b^{\kstar b}$, Eq.~\eqref{eq:exactcond} gives $-u\ln\bar\xi_b=\mu C_b(1-u)$, so $u(\mu C_b-\ln\bar\xi_b)=\mu C_b$. Since $\ln\bar\xi_b<0$,
\begin{equation*}
        \bar\xi_b^{\kstar b} = \frac{\mu C_b}{\mu C_b - \ln\bar\xi_b} = \frac{\mu C_b}{\mu C_b +|\ln\bar\xi_b|},
\end{equation*}
which lies in $(0,1)$. Taking logarithms,
\begin{equation}
    \kstar b = \frac{1}{|\ln\bar\xi_b|}\ln\left(1+\frac{|\ln\bar\xi_b|}{\mu C_b}\right).
    \label{eq:step2ratio}
\end{equation}
Doing the same for another block $b'$ and taking the ratio gives
\begin{equation}
    \frac{\kstar b}{\kstar{b'}} = \frac{|\ln\bar\xi_{b'}|}{|\ln\bar\xi_b|}\cdot
    \frac{\ln\bigl(1+|\ln\bar\xi_b|/(\mu C_b)\bigr)}{\ln\bigl(1+|\ln\bar\xi_{b'}|/(\mu C_{b'})\bigr)}.
    \label{eq:step4merged}
\end{equation}
This holds regardless of which limit is taken below; (1) and (2) differ only in which term inside each logarithm dominates.
\begin{enumerate}
    \item If $|\ln\bar\xi_b| \gg \mu C_b$ for every $b$, then $\ln\bigl(1+|\ln\bar\xi_b|/(\mu C_b)\bigr)\approx\ln\bigl(|\ln\bar\xi_b|/(\mu C_b)\bigr)=L_b$, giving
    \begin{equation*}
        \frac{\kstar b}{\kstar{b'}} \approx \frac{|\ln\bar\xi_{b'}|}{|\ln\bar\xi_b|}\cdot\frac{L_b}{L_{b'}}.
    \end{equation*}
    Setting this equal to $(C_{b'}/C_b)^{\gamma}$ and taking logarithms gives Eq.~\eqref{eq:gammax}.
    \item If instead $\mu C_b\gg|\ln\bar\xi_b|$ for every $b$, then $\ln\bigl(1+|\ln\bar\xi_b|/(\mu C_b)\bigr)\approx|\ln\bar\xi_b|/(\mu C_b)$, so Eq.~\eqref{eq:step2ratio} gives $\kstar b\approx1/(\mu C_b)$ and
    \begin{equation*}
        \frac{\kstar b}{\kstar{b'}} \approx \frac{C_{b'}}{C_b} = \left(\frac{C_{b'}}{C_b}\right)^{1},
    \end{equation*}
    independent of $\bar\xi_b,\bar\xi_{b'}$, so $\gamma=1$. Equivalently, every block receives the same wall-clock time, $\kstar bC_b\approx1/\mu$.
\end{enumerate}
\end{proof}

Theorem~\ref{them:ratio-append} concerns per-update counts $k_b=r_bd_b$, so it matches Eq.~\ref{eq:block_oversampling} exactly when blocks have equal dimension.

\section{MCMC Diagnostics}
\label{app:diagnostics}
\subsection{Effective Sample Size}

To compare the sampling efficiency of different methods, we compute the effective sample size (ESS) from the output chains. 
For each experiment, we keep samples up to a chosen wall-clock time and discard an initial burn-in fraction. 
The remaining post-burn-in samples from all chains are then combined to estimate the autocorrelation.

Let \(K\) be the number of chains, and \(n_i\) be the number of post-burn-in samples in chain \(i\). 
The total number of post-burn-in samples across all chains are $N = \sum_{i=1}^{K} n_i$.
We denote by \(\hat{\rho}_j(k)\) the estimated lag-\(k\) autocorrelation for parameter $j$.
Following autocovariance-based ESS estimators for MCMC \citep{geyer1992practical}, 
we truncate the autocorrelation sum using Geyer's initial positive sequence rule. 
Specifically, we choose the largest truncation index \(m_j\) such that the adjacent autocorrelation-pair sums remain positive up to that point, i.e. $\hat{\rho}_j(2m_j) + \hat{\rho}_j(2m_j+1) > 0$.
The effective sample size for parameter $j$ is then
\begin{equation}
    \mathrm{ESS}_j
    =
    \frac{N}
    {
        \max\left[
        1,\,
        1 + 2\sum_{k=1}^{2m_j+1}\hat{\rho}_j(k)
        \right]
    }, 
\end{equation}

\begin{figure*}[htp]
    \centering
    \includegraphics[width=1\textwidth]{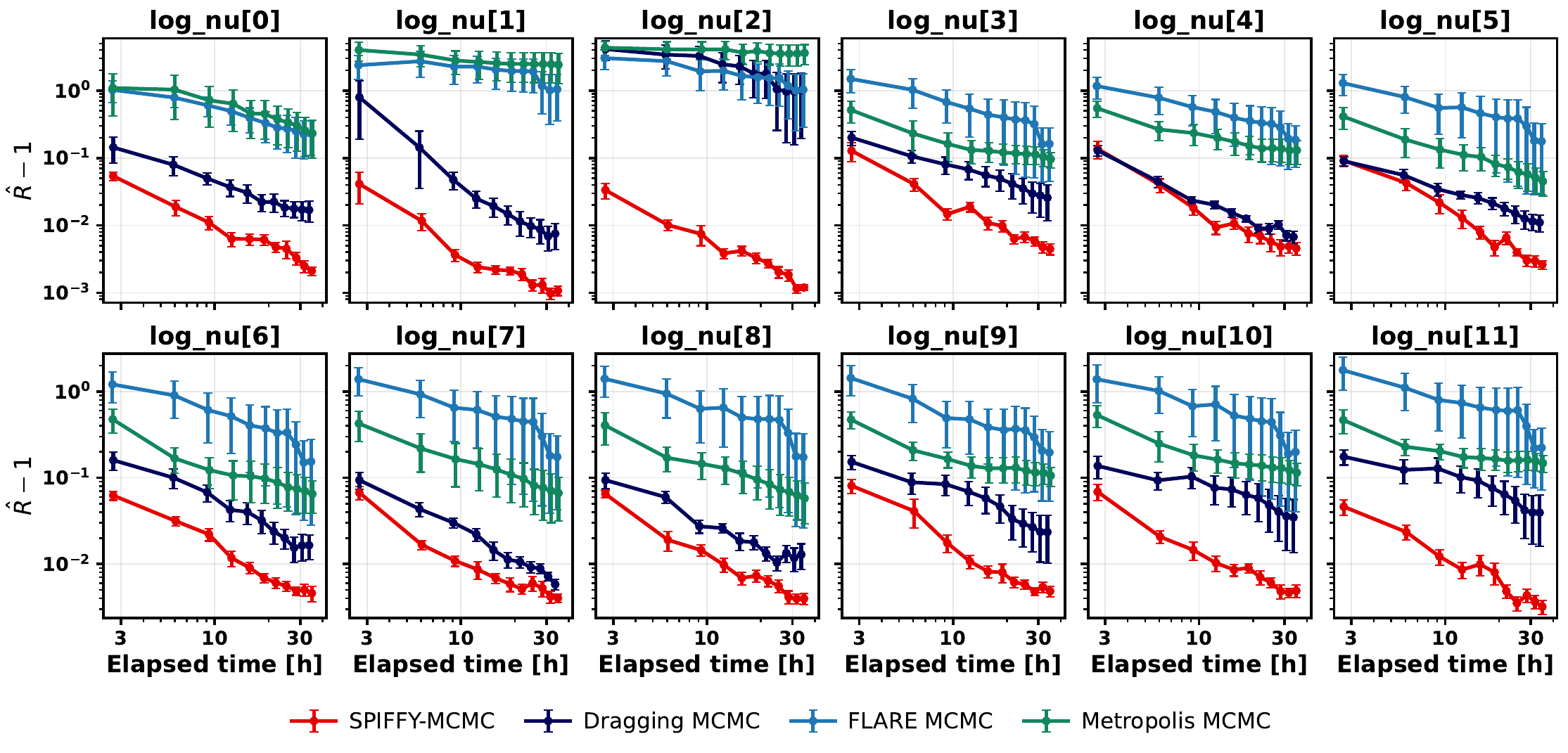}
    \caption{$\hat{R}-1$ as a function of elapsed time for the full sampled parameters in GP regression model. The four methods compared are \name\ (red curve), dragging MCMC (dark blue curve), FLARE MCMC (light blue curve), and Metropolis MCMC (green curve). Both the $x$- and $y$-axes are shown on logarithmic scales.
    }
    \label{full_r_vs_time_source_GP}

\end{figure*}
\begin{figure*}[t]
    \centering
    \includegraphics[width=1\textwidth]{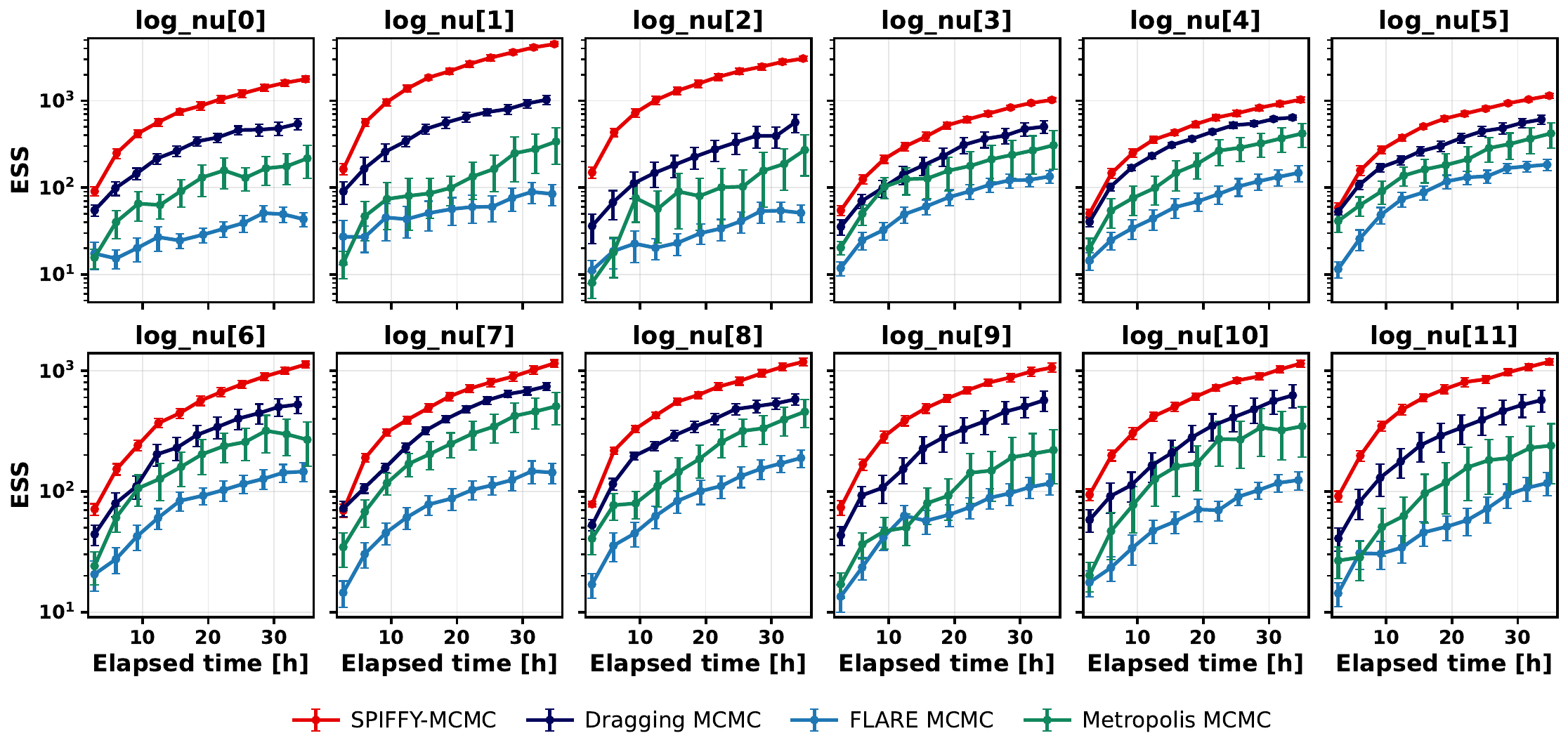}
    \caption{ESS as a function of elapsed time for all sampled parameters in GP regression model. The four methods compared are \name\ (red curve), dragging MCMC (dark blue curve), FLARE MCMC (light blue curve), and Metropolis MCMC (green curve). The $y$-axis is shown on logarithmic scale.}
    \label{ess_vs_time_source_GP}
\end{figure*}

\subsection{Gelman-Rubin Statistic}

We also monitor convergence using the classic Gelman-Rubin potential scale reduction factor, \(\hat{R}\) \citep{gelman1992inference}. 
Also, we keep the post-burn-in samples of each chain when using Gelman-Rubin convergence method.

Let \(m\) be the number of chains and \(n\) be the number of samples per chain. 
For parameter \(x_j\), define the mean and sample variance of chain \(i\) as
\begin{equation}
    \bar{x}_{i,j}
    =
    \frac{1}{n}
    \sum_{t=1}^{n} x_{i,t,j},
    \qquad
    s_{i,j}^{2}
    =
    \frac{1}{n-1}
    \sum_{t=1}^{n}
    \left(x_{i,t,j}-\bar{x}_{i,j}\right)^2 .
\end{equation}
The mean over chains is
\begin{equation}
    \bar{x}_{\cdot,j}
    =
    \frac{1}{m}
    \sum_{i=1}^{m}
    \bar{x}_{i,j}.
\end{equation}
The between-chain variance and within-chain variance are
\begin{equation}
    B_j
    =
    \frac{n}{m-1}
    \sum_{i=1}^{m}
    \left(\bar{x}_{i,j}-\bar{x}_{\cdot,j}\right)^2,
    \qquad
    W_j
    =
    \frac{1}{m}
    \sum_{i=1}^{m}
    s_{i,j}^{2}.
\end{equation}
The Gelman-Rubin statistic for parameter \(x_j\) is therefore
\begin{equation}
    \hat{R}_j
    =
    \sqrt{
    \bigg(\frac{n-1}{n}W_j + \frac{1}{n}B_j \bigg) \big/ W_j }.
\end{equation}
Values of \(\hat{R}_j\) close to one indicate that the between-chain variance is comparable to the within-chain variance, suggesting convergence.

\section{Additional Experimental Details and Results}
\label{app:extra-results}

We provide additional details about all three experiments along with ESS plots as a function of time and pairwise plots below. 

\subsection{Gaussian Process Regression}
\label{app:GP-details}

The experiment is adapted from the GP model of Neal~\cite{neal2011mcmc}, in which changing some covariance related parameters requires an expensive matrix decomposition, while several remaining covariance parameters can be updated much more cheaply after the decomposition has been cached. 

For observations $\{({z}_i,y_i)\}_{i=1}^{n}$, where ${z}_i\in\mathbb{R}^{12}$, we generate $y_i = f({z}_i) + \epsilon_i$ where $\epsilon_i \sim \mathcal{N}(0,0.35^2)$ with nonlinear regression function
\begin{align}
f(\mathbf{z}) ={}&
    0.65z_1^2
    +0.75\sin\!\left(0.35+(4+0.45z_1)z_2 \right)
    \nonumber\\
    &+0.9\cos\!\left(0.15+4.5z_3+0.12z_2^2 \right).
\label{eq:gp-true-function}
\end{align}
Only the first three covariates enter the regression function directly. To create correlated among the input covariates, 
$z_4,z_5,z_6$ are strongly correlated with $z_1,z_2,z_3$, respectively, while $z_7,z_8,z_9$ provide moderately correlated proxies. The remaining covariates $z_{10},z_{11},z_{12}$ are independent noise variables. 

The prior for the twelve-dimensional vector $\log\boldsymbol{\nu}$ is multivariate Gaussian. Each coordinate has mean $\log(0.5)$ and standard deviation $1.8$, and every pair has prior correlation $0.69$. The remaining parameters have independent Gaussian priors: $\log\eta \sim \mathcal{N}(\log 1,1.5^2), \log\sigma_0 \sim \mathcal{N}(\log 0.5,1.5^2)$ and $\log c_k \sim \mathcal{N}(\log 0.1,1)$ where $k=1,\ldots,14$. 
To improve exploration of the multimodal posterior, we augment the slow block updates with the single coordinate Gaussian random-walk that select one $\log \nu_j$ uniformly at random. 
In addition, the adaptive Metropolis method \citep{Haario2001} is used for adapting the proposal covariance.

\subsubsection{Results}
Fig.~\ref{full_r_vs_time_source_GP} shows the $\hat{R}-1$ value for all slow parameters and Fig.~\ref{ess_vs_time_source_GP} shows ESS as a function of time. 
Specifically, the numbers of samples collected for \name, dragging MCMC, FLARE MCMC, and Metropolis MCMC are approximately 94600, 38000, 50600, and 48000, respectively. 
Across all 12 slow parameters, \name\ converges consistently while also giving the highest ESS value. We also see that standard MCMC in particular shows noticeably higher variance across runs for ESS, with wide error bars reflecting chains that occasionally are stuck within the allotted time, while SPIFFY-MCMC’s error bars remain comparatively tight across all parameters for both ESS and $\hat{R}-1$.

\subsection{Cosmic Microwave Background}
\label{app:cmb-details}
In realistic CMB analyses, the posterior distribution is usually high-dimensional and can contain strong parameter correlations. 
Therefore, direct evaluation of the full posterior distribution is computationally inefficient. 
MCMC methods provide a practical alternative by generating samples that represent the target posterior distribution after convergence. 
These samples can then be used to estimate marginalized constraints, credible intervals, and correlations among cosmological parameters. For this experiment, we have 15 sampled parameters, split into 3 computationally-similar blocks which are listed in Table~\ref{table_params_descriptions_cmb_seis} along with their descriptions.

\begin{table*}[t]
\centering
\footnotesize
\renewcommand{\arraystretch}{1.12}
\setlength{\tabcolsep}{4pt}
\begin{tabularx}{\textwidth}{
    >{\centering\arraybackslash}m{0.13\textwidth}
    >{\centering\arraybackslash}m{0.055\textwidth}
    >{\centering\arraybackslash}m{0.27\textwidth}
    >{\raggedright\arraybackslash}X
}
\toprule[1.2pt]
\tablehead{Experiment} &
\tablehead{Block} &
\tablehead{Parameters} &
\tablehead{Description} \\
\midrule[0.7pt]

\multirow[c]{11}{=}[-3\baselineskip]{
\textbf{Cosmic Microwave Background}\\[2pt]
\paramcount{15}}
&
\multirow[c]{6}{=}[-2.5\baselineskip]{
\textbf{1}\\
\paramcount{6}}
&
\texttt{logA}
&
Logarithmic amplitude of the primordial scalar perturbations,
\(\log A \equiv \log(10^{10}A_s)\).
\\

&
&
\texttt{n\_s}
&
Scalar spectral index controlling the scale dependence of the
primordial scalar power spectrum.
\\

&
&
\texttt{H0}
&
Present day Hubble expansion rate, expressed in
\(\mathrm{km\,s^{-1}\,Mpc^{-1}}\).
\\

&
&
\texttt{tau\_reio}
&
Optical depth due to reionization.
\\

&
&
\texttt{omega\_b}
&
Physical baryon density,
\(\omega_b=\Omega_b h^2\), where \(\Omega_b\) is the present day
baryon density parameter and \(h\) is the dimensionless Hubble parameter.
\\

&
&
\texttt{omega\_cdm}
&
Physical cold dark matter density,
\(\omega_{\rm cdm}=\Omega_{\rm cdm} h^2\), where
\(\Omega_{\rm cdm}\) is the present day cold dark matter density parameter.
\\

\cmidrule(lr){2-4}

&
\shortstack{\textbf{2}\\\paramcount{1}}
&
\texttt{A\_planck}
&
Overall calibration amplitude for the Planck likelihood.
\\

\cmidrule(lr){2-4}

&
\multirow[c]{4}{=}[-0.5\baselineskip]{
\textbf{3}\\
\paramcount{8}}
&
\texttt{amp\_\{143,217,143x217\}}
&
Amplitudes of the residual foreground power-law templates for the
\(143\times143\), \(217\times217\), and \(143\times217\)
temperature spectra.
\\

&
&
\texttt{n\_\{143,217,143x217\}}
&
Power-law indices of the corresponding residual foreground templates.
\\

&
&
\texttt{calTE}
&
Multiplicative calibration factor for the TE cross spectrum.
\\

&
&
\texttt{calEE}
&
Multiplicative calibration factor for the EE spectrum.
\\

\midrule[0.7pt]

\multirow[c]{11}{=}[-4.5\baselineskip]{
\textbf{Seismological Source}\\[2pt]
\paramcount{20}}
&
\multirow[c]{7}{=}[-2.5\baselineskip]{
\textbf{1}\\
\paramcount{12}}
&
\texttt{width}, \texttt{length}
&
Fault width and length in the down-dip and along-strike directions,
respectively.
\\

&
&
\texttt{north\_shift}, \texttt{east\_shift}
&
Northward and eastward offsets of the rectangular source relative to
the reference event location.
\\

&
&
\texttt{dip}, \texttt{depth}
&
Dip angle of the fault plane and depth of the rectangular source,
respectively.
\\

&
&
\texttt{strike}
&
Strike angle of the fault plane.
\\

&
&
\texttt{slip}, \texttt{rake}
&
Average slip amplitude and slip direction angle on the fault plane,
respectively.
\\

&
&
\texttt{time}
&
Source origin time offset relative to the reference event time.
\\

&
&
\texttt{nucleation\_x}, \texttt{nucleation\_y}
&
Rupture nucleation coordinates in the along-strike and down-dip
directions, respectively.
\\

\cmidrule(lr){2-4}

&
\multirow[c]{4}{=}[-2\baselineskip]{
\textbf{2}\\
\paramcount{8}}
&
\texttt{Laquila\_ascxn\_offset},
\texttt{Laquila\_dscxn\_offset}
&
Constant line of sight displacement offsets for the ascending and
descending InSAR scenes.
\\

&
&
\texttt{Laquila\_ascxn\_range\_ramp},
\texttt{Laquila\_dscxn\_range\_ramp}
&
Linear displacement ramps along the range direction for the two
InSAR scenes.
\\

&
&
\texttt{Laquila\_ascxn\_azimuth\_ramp},
\texttt{Laquila\_dscxn\_azimuth\_ramp}
&
Linear displacement ramps along the azimuth direction for the two
InSAR scenes.
\\

&
&
\texttt{h\_SAR[0]}, \texttt{h\_SAR[1]}
&
Noise-scaling hyperparameters associated with the two SAR data sets.
\\

\bottomrule[1.2pt]
\end{tabularx}
\caption{Definitions and block assignments of the sampled parameters
used in the cosmic microwave background and seismological
rectangular-source experiments. Blue bracketed numbers indicate the
number of parameters in each experiment or block.}
\label{table_params_descriptions_cmb_seis}
\end{table*}

\begin{figure*}[htp]
    \centering
    \includegraphics[width=1\textwidth]{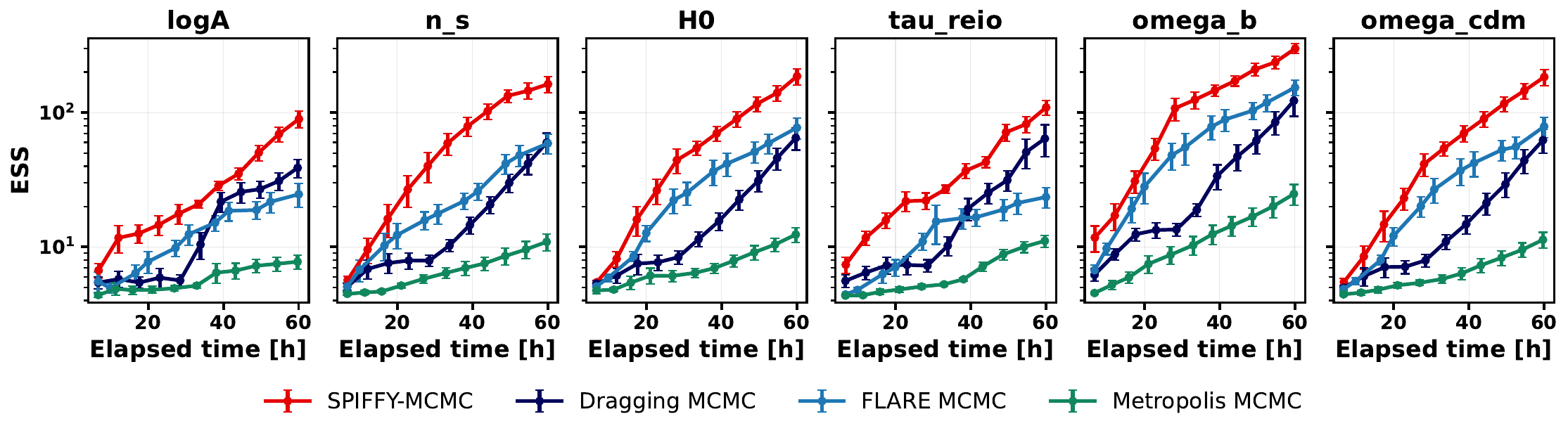}
    \caption{ESS as a function of elapsed time for different sampled parameters in cosmological constraints. The four methods compared are \name\ (red curve), dragging MCMC (dark blue curve), FLARE MCMC (light blue curve), and Metropolis MCMC (green curve). The $y$-axis is shown on logarithmic scale.}
    \label{ess_vs_time_all_cdm}
\end{figure*}

For this experiment, only the 6 sampled parameters in Block~0 enter the theory calculation performed by \textsc{CLASS}, whereas the parameters in Blocks 1 and 2 are nuisance parameters that only require fast likelihood evaluations. In the finest layer, \(j=0\), we evaluate the theory model with the nonlinear correction enabled, i.e. $\texttt{non\_linear}=\texttt{hmcode}$ and $\texttt{sBBN file}=\texttt{sBBN\_2017.dat}$. Thus, the finest layer provides the most accurate theory prediction used in this experiment.
The coarse layer, \(j=1\), uses a cheaper linear theory approximation by setting $\texttt{non\_linear}=\texttt{None}$. The final Markov chain targets the finest layer posterior, while the coarsest layer serves as a lower-fidelity approximation that improves proposal efficiency and reduces the number of expensive nonlinear CLASS evaluations.

\subsubsection{Results}
\begin{figure*}[t]
    \centering
    \includegraphics[width=1\textwidth]{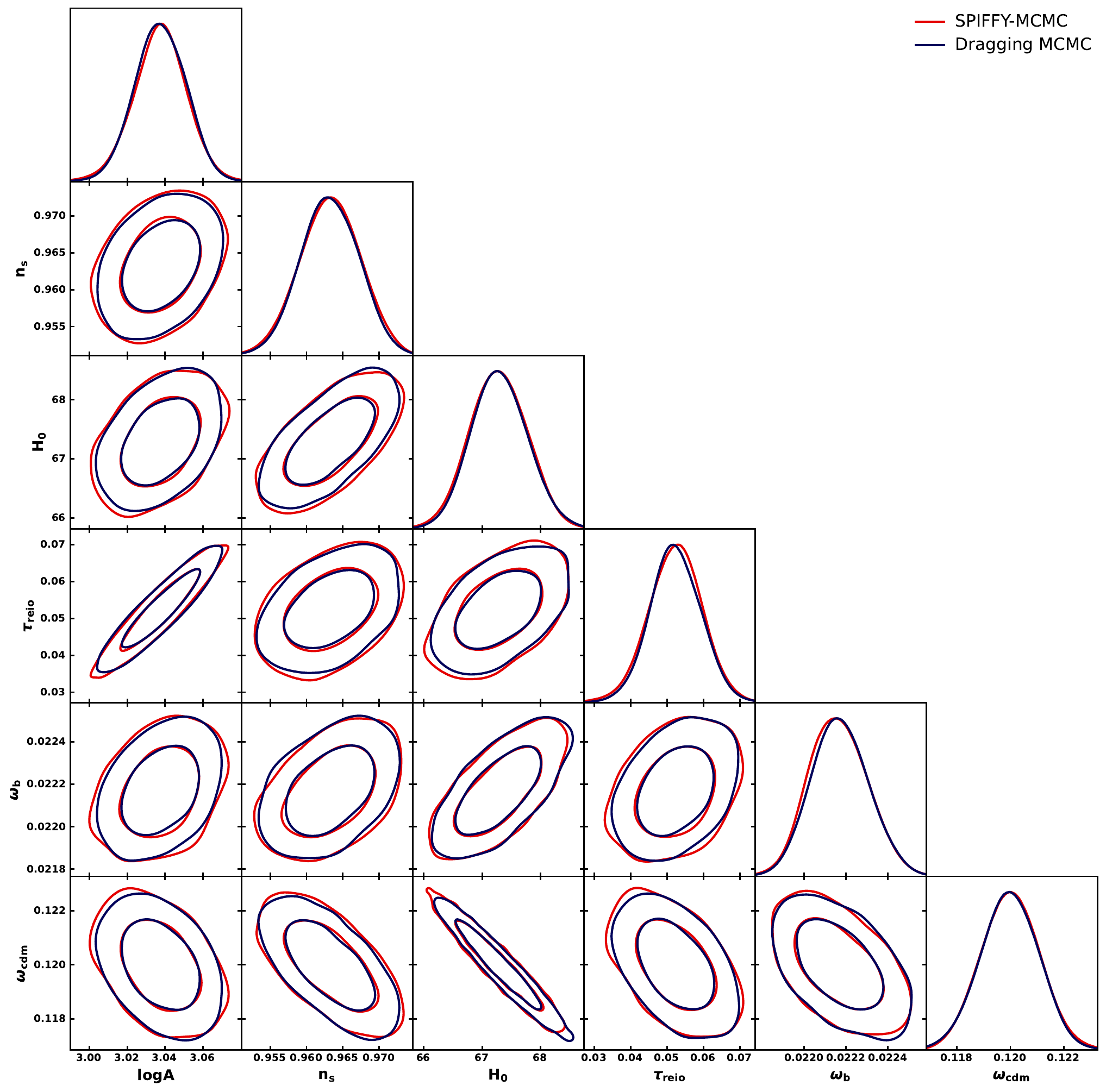}
    \caption{
        Marginalized posterior comparison for the CMB parameter inference.
        The diagonal panels show the 1D marginalized posterior distributions, while the lower triangle panels show the 2D marginalized contours.
        The contours correspond to the $68\%$ and $95\%$ credible regions.
        The red and dark blue lines represent the distributions for \name\ and dragging MCMC, respectively.
    }
    \label{cmb_triangle_full_samples}
\end{figure*}

The numbers of samples collected for \name, dragging MCMC, FLARE MCMC, and Metropolis MCMC are approximately 2000, 4500, 4500, and 6300, respectively. 
Mean ESS curves as a function of time are in Fig.~\ref{ess_vs_time_all_cdm}. Clearly, \name\ yields the highest ESS across all dimensions, showing that \name\ leverages the speedup offered by both cheap fidelity approximations as well as fast-slow parameters. For the CMB posterior comparison, we post-process the chains using GetDist \citep{Lewis:2019xzd} to get the two dimensional (2D) marginalized contours and marginalized one dimensional (1D) posteriors. 
For each sampler, four independent chains are combined after discarding an initial burn-in fraction of $f_{\rm burn}=0.3$.
The resulting marginalized posterior distributions are shown in
Fig.~\ref{cmb_triangle_full_samples}. 
The diagonal panels show the marginalized 1D posterior densities, while the off-diagonal lower triangle panels show the 2D marginalized contours. 
The contours are computed with GetDist using the Kernel Density Estimation (KDE) procedure and correspond to the $68\%$ and $95\%$ credible regions.  
Additionally, to assess the sampling accuracy of \name, we compare its 2D marginalized contours and 1D marginalized posterior
distributions with those obtained from Cobaya's default MCMC sampler with
dragging enabled, dragging MCMC. 
The marginalized posterior distributions show that the \name\ results are consistent with those from dragging MCMC, indicating that \name\ provides reliable posterior inference for the CMB cosmological parameters. 

\subsection{Seismological Source}

For this case, we use the rectangular-source model for the 2009 L'Aquila earthquake. 
To infer the posterior distribution of the rectangular source parameters from the observed geodetic and seismic data, the sampled parameters are grouped into a slow source block and a fast nuisance block. 
The slow block requires updating the Green's function based forward model prediction. 
The fast block only modifies the likelihood evaluation without changing the source parameters itself.

Because decimation factor controls the accuracy and computational cost of the source model, we set different values of decimation factors across the fidelity layers. 
Specifically, we set the geodetic decimation factors to 1 and 4 for the finest and coarsest layers, respectively.
The total number sampled parameters are 20 and the specific parameters in each block along with their descriptions are listed in Table~\ref{table_params_descriptions_cmb_seis}.

\subsubsection{Results}
\begin{figure*}[t]
    \centering
    \includegraphics[width=1\textwidth]{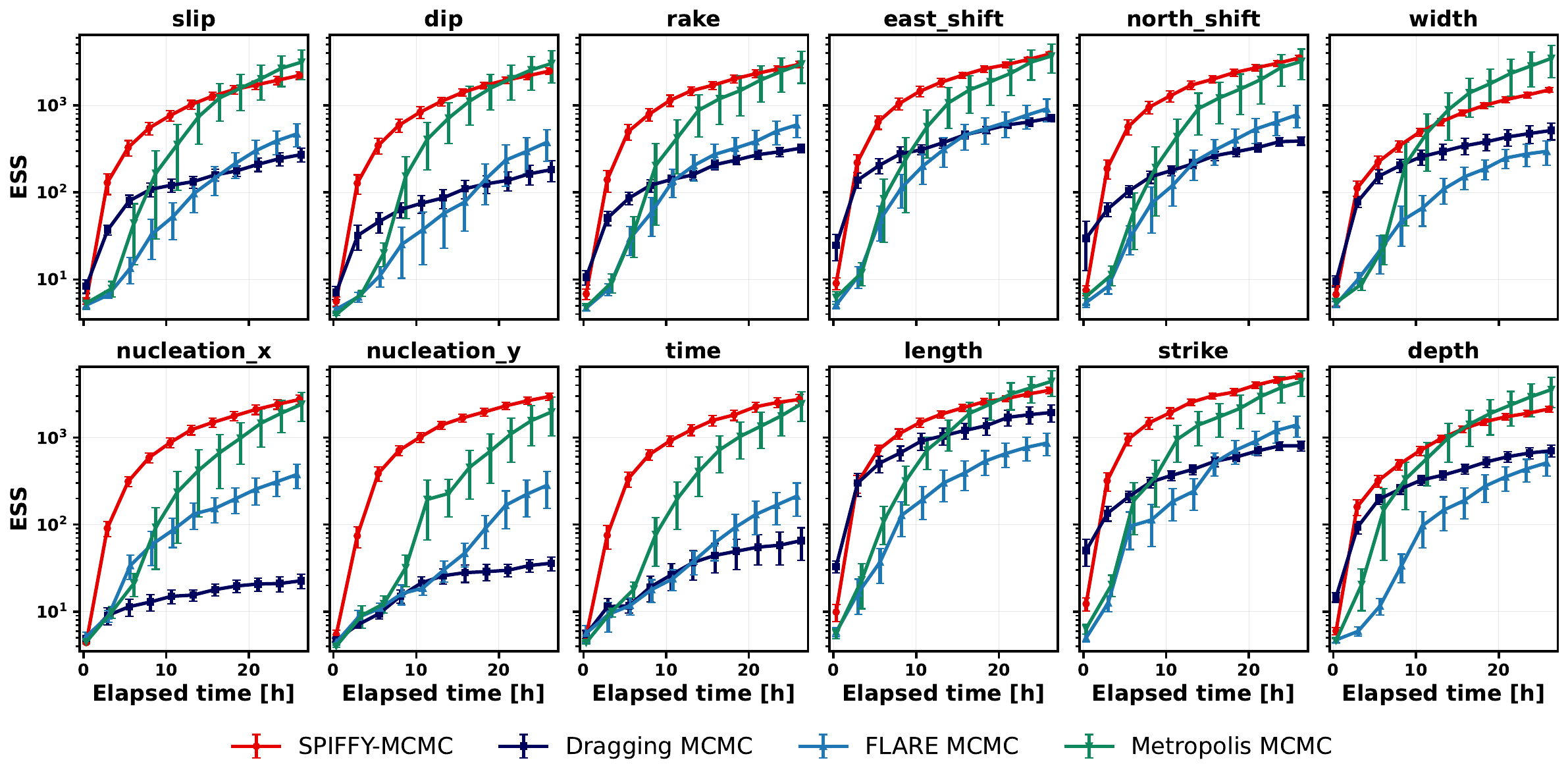}
    \caption{ESS as a function of elapsed time for different sampled parameters in seismological source. The four methods compared are \name\ (red curve), dragging MCMC (dark blue curve), FLARE MCMC (light blue curve), and Metropolis MCMC (green curve). The $y$-axis is shown on logarithmic scale.}
    \label{ess_vs_time_source_seismology}
\end{figure*}

The numbers of samples collected for \name, dragging MCMC, FLARE MCMC, and Metropolis MCMC are approximately 333890, 350590, 295000, and 493080, respectively. 
The mean ESS curves as a function of time for all 12 slow parameters are in Fig.~\ref{ess_vs_time_source_seismology}. We note that for some parameters, standard MCMC achieves comparable ESS values despite poor $\hat{R}-1$ performance. ESS reflects how many effectively independent samples a chain has produced given its own autocorrelation, while $\hat{R}-1$ reflects whether independent chains agree with one another; a chain can generate samples rapidly within a single mode of the nucleation-parameter posterior, yielding a healthy-looking ESS, while still failing to communicate with chains exploring other modes, yielding a high $\hat{R}-1$. This is consistent with the multi-modality expected in these parameters' error bars for $\hat{R}-1$ and underscores why we report both diagnostics jointly. ESS alone would have overstated the reliability of the baselines' convergence in this setting.

\begin{figure*}[t]
    \centering
    \includegraphics[width=1\textwidth]{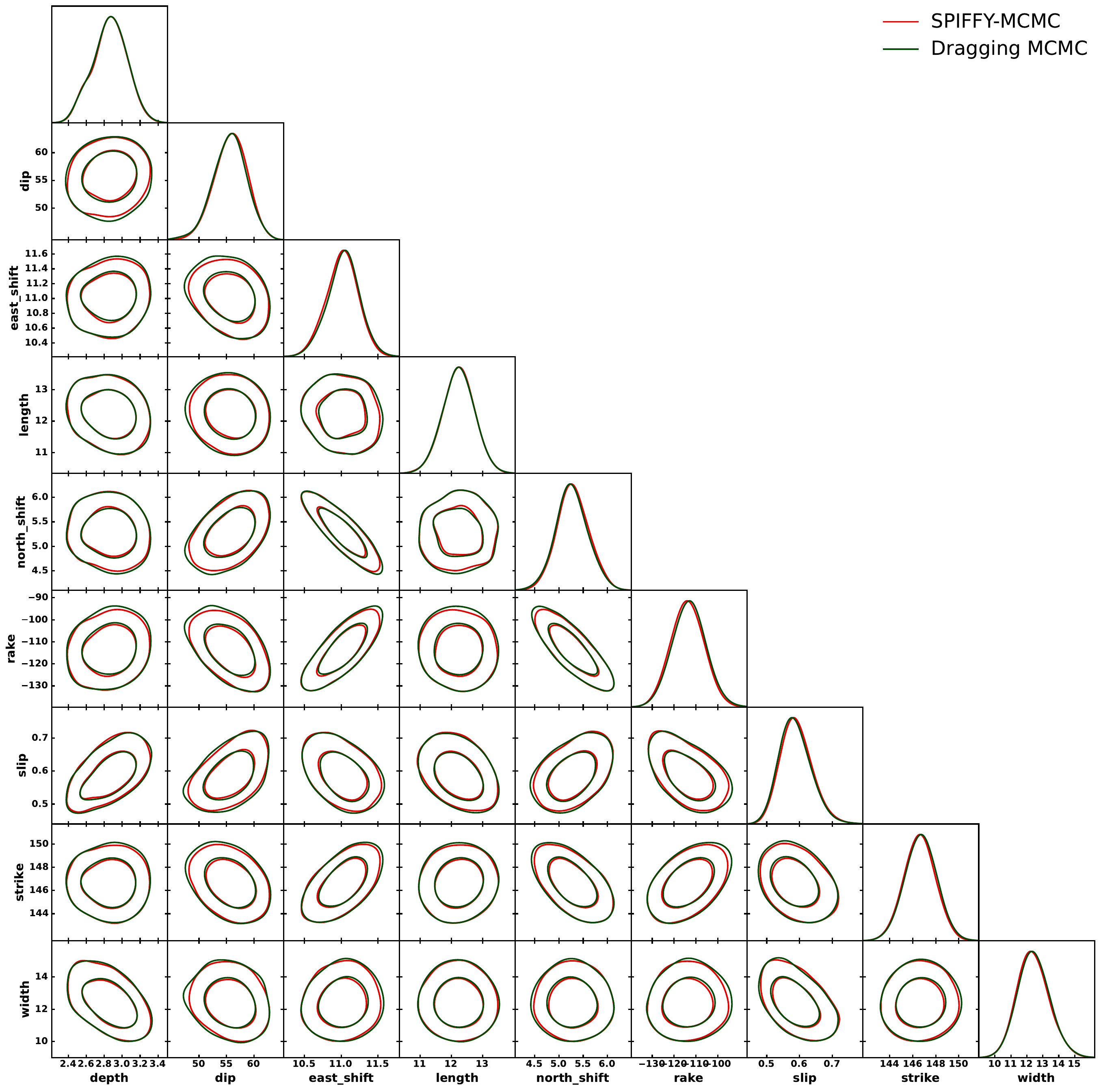}
    \caption{
        Marginalized posterior comparison for the seismological source parameter inference.
        The diagonal panels show the 1D marginalized posterior distributions, while the lower triangle panels show the 2D marginalized contours.
        The contours correspond to the $68\%$ and $95\%$ credible regions.
        The red and dark green lines represent the distributions for \name\ and Dragging MCMC, respectively.
    }
    \label{seismology_triangle_full_samples}
\end{figure*}

For the seismological source posterior comparison, we post-process the chains with GetDist to obtain the 2D marginalized contours and 1D marginalized posterior distributions.
For \name\, four independent chains are combined after discarding an initial burn-in fraction of $f_{\rm burn}=0.3$. The resulting marginalized posterior distributions are shown in Fig.~\ref{seismology_triangle_full_samples}. 
The 2D contours correspond to the $68\%$ and $95\%$ credible regions. Overall, the 2D marginalized contours and 1D posterior distributions from the two samplers agree well, indicating that \name\ provides reliable posterior inference.

\section{Ablative Study}

For \name\/, the main sensitive hyper-parameters are oversampling power $\gamma$, inner-step $M$ and multi-layers $J$. We tune the different values of these three components separately in the CMB experiment to analyze the impact for sample mixing and convergence. For each setting, we use 4 chains with a burn-in fraction of 0.3.

\subsection{Oversampling Power $\gamma$}
\begin{figure*}[htp]
    \centering
    \begin{subfigure}{1\textwidth}
        \centering
        \includegraphics[width=1\textwidth]{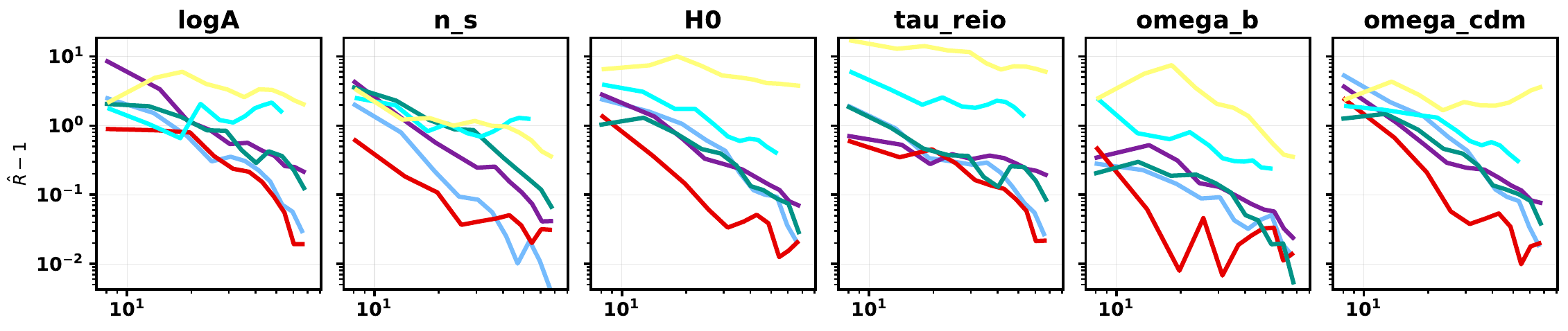}
    \end{subfigure}
    \begin{subfigure}{1\textwidth}
        \centering
        \includegraphics[width=1\textwidth]{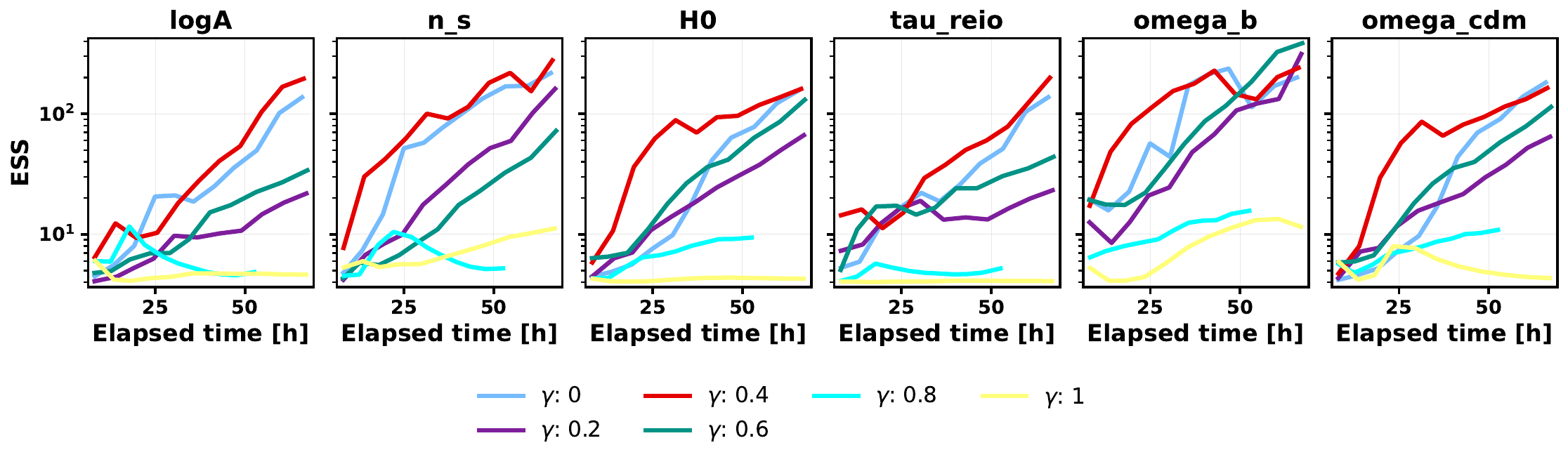}
    \end{subfigure}
    \caption{Comparison of different oversampling powers, $\gamma$, for \name\ in the CMB experiment. The blue, purple, red, green, cyan and yellow curves correspond to $\gamma=0$, $0.2$, $0.4$, $0.6$, $0.8$, and $1$, respectively. 
    }
    \label{app:oversample-ablation}
\end{figure*}

To assess sensitivity to the oversampling exponent, we conduct an ablation over $\gamma$, comparing $\gamma = 0, 0.2, 0.4, 0.6, 0.8, 1$ (blue, purple, red, green, cyan and yellow curves, respectively) in Figure~\ref{app:oversample-ablation}, which lets us isolate how much of \name's performance depends on the specific choice of $\gamma$ rather than on the block-fidelity structure itself. 
Based on the comparison of \name\ across different oversampling powers using $\hat{R}-1$ and ESS metrics, $\gamma = 0.4$ provides the best overall performance among the tested settings. This value is also commonly used in practice in cosmological inference settings. 

\subsection{Inner-step $M$}
\label{inner-step-section}

\begin{figure*}[htp]
    \centering
    \begin{subfigure}{1\textwidth}
        \centering
        \includegraphics[width=1\textwidth]{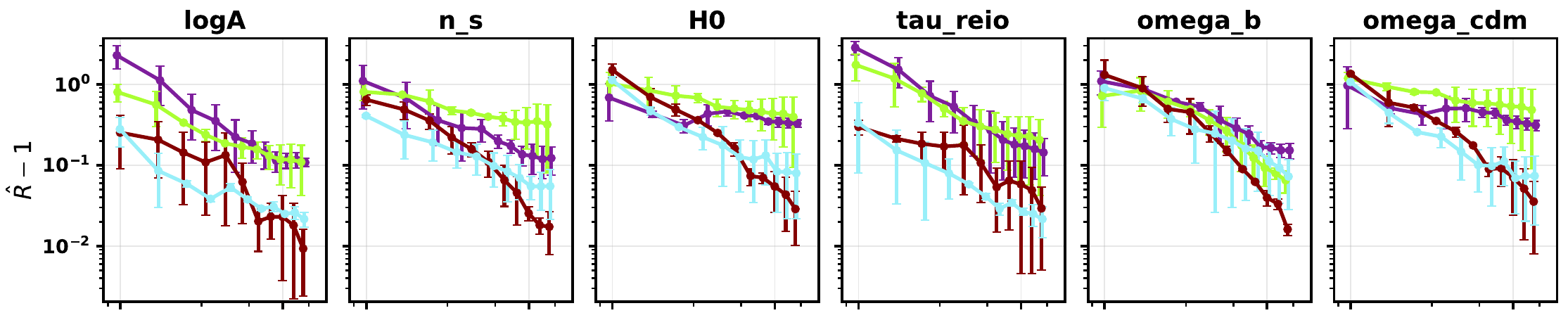}
    \end{subfigure}
    \begin{subfigure}{1\textwidth}
        \centering
        \includegraphics[width=1\textwidth]{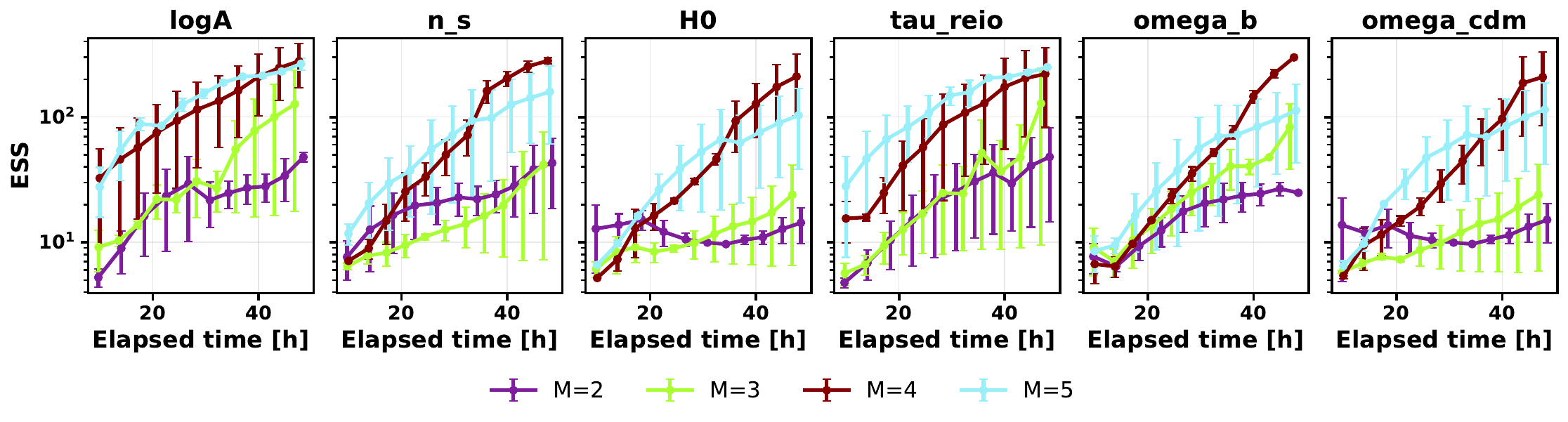}
    \end{subfigure}
    \caption{Comparison of different inner step, $M$, for \name\ in the CMB experiment. The purple, green, brown and blue curves correspond to $M=2$, $3$, $4$, and $5$, respectively. 
    }
    \label{app:inner_step_ablation}
\end{figure*}

We tune the $M$ using \name, selecting $M = 2, 3, 4, 5$ (purple, green, brown and blue curves, respectively) in Figure~\ref{app:inner_step_ablation} with $J=1$ fixed for each setting. The ratio of averaged evaluation time for per step of the coarsest layer to that of the finest layer is approximately 0.46. For each setting, we perform 2 independent runs to get the standard error of the mean. 
Based on the $\hat{R}-1$ and ESS metrics, \name\ with $M=4$ outperforms other settings. 

\subsection{Multi-layers $J$}

\begin{figure*}[htp]
    \centering
    \begin{subfigure}{1\textwidth}
        \centering
        \includegraphics[width=1\textwidth]{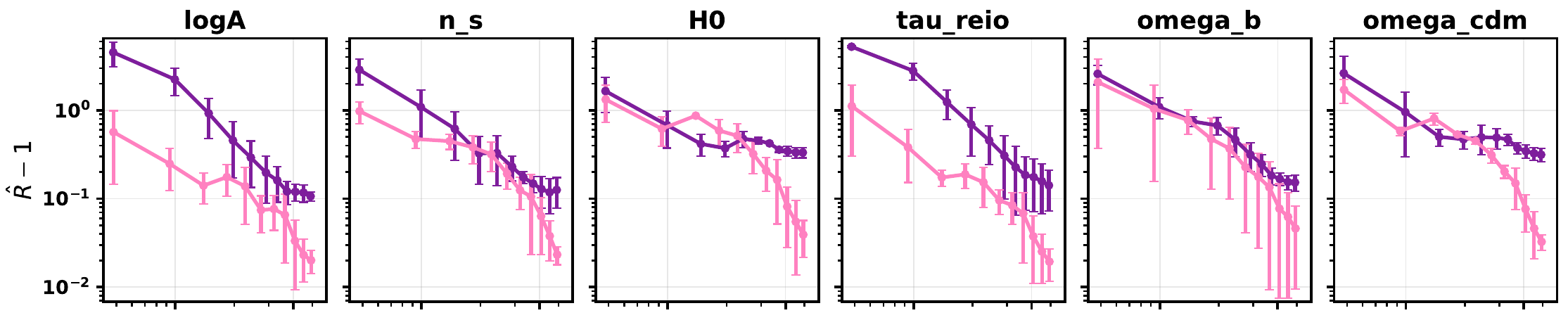}
    \end{subfigure}
    \begin{subfigure}{1\textwidth}
        \centering
        \includegraphics[width=1\textwidth]{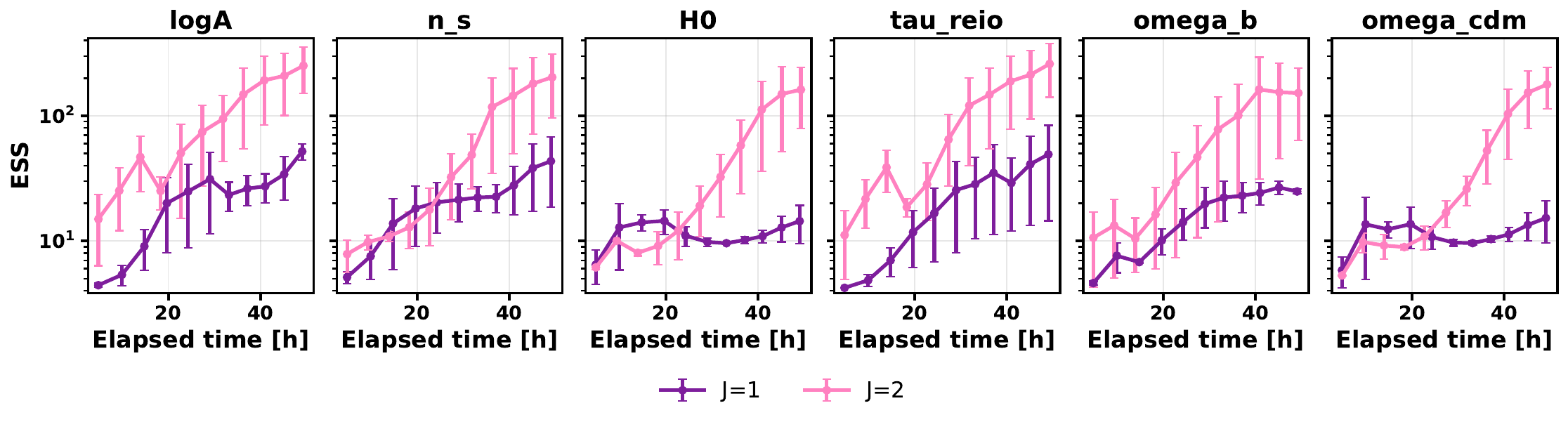}
    \end{subfigure}
    \caption{Comparison of different multi-layers, $J$, for \name\ in the CMB experiment. The purple and pink curves correspond to $J=1$ and $2$, respectively. 
    }
    \label{app:layers_ablation}
\end{figure*}

We change the $J$ with \name, using $J=1$ and $2$ (purple and pink curves, respectively) in Figure~\ref{app:layers_ablation} with $M=2$ fixed for each setting. 
For $J=1$ setting, the ratio of averaged evaluation time per step of the coarsest layer to that of the finest layer is approximately 0.46. 
For the $J=2$ setting, the corresponding ratios of the coarsest to the middle layer and of the middle to the finest layer are approximately 0.58 and 0.50, respectively. 
As Section~\ref{inner-step-section} shown, we perform 2 independent runs to get the standard error of the mean for each setting. The results illustrate that \name\ with $J=2$ outperforms that with $J=1$.

\section{Computational Infrastructure}
All sampling experiments were performed on CPU-only cluster nodes equipped with AMD EPYC or Intel Broadwell processors and 512 GB--1 TB of memory per node. 
A typical MPI run used four parallel processes on one node, with one CPU core and 8 GB of memory per process, for a total allocation of four CPU cores and 32 GB of memory. 
The compute nodes ran Rocky Linux 8. 
Post processing and visualization were performed using NumPy 2.4.3, SciPy 1.17.1, pandas 3.0.1, Matplotlib 3.10.8, and GetDist 1.7.6.

\end{document}